\documentclass[11pt]{article}
\usepackage[font=small,format=plain,labelfont=bf,up,textfont=normal,up]{caption}
\usepackage{tabularx}
\usepackage{booktabs}
\usepackage{array}
\newcommand{\st}[1]{\makebox[1.45em][l]{$^{#1}$}}
\usepackage[sort]{natbib}
\setcitestyle{aysep={}}
\usepackage{graphicx}
\usepackage[hang, flushmargin, bottom]{footmisc}
\usepackage{dcolumn}  

\usepackage[margin=24mm]{geometry}
\usepackage{url}
\usepackage[position=top, textfont=footnotesize]{subfig}
\usepackage{setspace}
\usepackage{courier}
\usepackage{amsmath}
\usepackage[section]{placeins} 
\usepackage{titlesec}
\titleformat{\section}{\large\bf}{\thesubsection.}{0.3em}{}
\titleformat{\subsection}{\normalfont\sc\it}{\thesubsection.}{0.3em}{}
\newcommand\EatDot[1]{}
\usepackage{siunitx} 
\usepackage[T1]{fontenc}

\title{Should We Let the LLM Decide? Diagnosing How Model Priors Bias Annotations and Downstream Estimates \vspace{0.5cm}}

\author{Joan C. Timoneda\thanks{Assistant Professor of Political Science and Co-director of the Computational Social Science Lab, Purdue University. timoneda@purdue.edu.}}

\date{}

\begin{document}

\maketitle

\thispagestyle{empty}

\begin{abstract}
\noindent Social scientists are converging on decoder-only LLM methods for text classification through prompting or QLoRA fine-tuning. Yet encoders still match or outperform decoders on many tasks, and recent work shows that errors across model families are structurally different, affecting both measurement and downstream bias. To explore these error structures, I introduce an encoder-decoder bridge that connects a frozen bidirectional encoder to a frozen decoder via a small trained projection. While the bridge performs on par with a fine-tuned encoder and a QLoRA-fine-tuned decoder, its key benefit is to decompose LLM annotation error: by removing or replacing each of the bridge's components and comparing them to base model annotations, we can separate the role of \textit{model priors} and \textit{text difficulty} in generating labeling errors. Using datasets on political nostalgia, COVID-19 misinformation, Supreme Court opinions, and incivility in party rhetoric, I produce three main findings around LLM annotation error. First, pattern knowledge from pretraining helps decoders annotate without labeled examples, but their priors about concepts and groups in the text lead to biased annotations. For instance, most prompted decoders label a tweet as uncivil more often if it mentions Democrats and not Republicans. Second, the error structure is compositional, and fine-tuning does not undo it. A bridge with a pretrained decoder inherits that decoder's errors. Third, annotation errors bias downstream estimates in two opposing directions, which can cancel out and hide the bias. Prompted decoders err at different rates across groups of interest, which biases regression coefficients beyond what their lower accuracy explains. This bias can cancel out in a validation sample and reappear in the full data. Failing to understand the complete error structure of LLM annotations risks reaching conclusions based on LLM priors and expectations, not the content of the texts themselves.
\end{abstract}

\pagebreak

\setcounter{page}{1}

\setstretch{2}

\noindent Prompted decoder LLMs such as GPT or Claude are increasingly replacing supervised classifiers like BERT and RoBERTa in political text annotation tasks. These models require no training data and are believed to be more capable, and they can be easier and cheaper to run in some circumstances. Existing work uses them to measure legislative incivility, political violence events, populist rhetoric in party manifestos, or online misinformation, converting unstructured text into structured variables for downstream analysis \citep{gilardi2023chatgpt, tornberg2025large, timoneda2025synthetic, halterman2025codebook}. In most cases, model choice is treated as a technical decision focused on maximizing model performance, yet doing so overlooks the problem of decoder LLM \textit{priors}: these models store pattern knowledge in their weights about what concepts mean and where they tend to appear in the training data. They then bring these expectations to each annotation decision they make. In essence, their advantage in not requiring training data shifts decisions to the priors. Relying on these priors for annotation is problematic because they vary by model and construct and can introduce systematic bias in the direction of the model's expectations about the units or groups in the downstream analyses.\footnote{We use \textit{prior}, \textit{expectation} and \textit{belief} interchangeably in a narrow, operational sense and exclusively as a property of the weights, not an anthropomorphic claim about cognition or intent. A model has a belief about a group when the final annotations move in a given direction for that specific group beyond what the texts themselves would justify. We measure this first by comparing a model's errors across groups while holding the difficulty of the texts fixed; and second, by switching the group cue and leaving the rest of the text unchanged.} A model can be both the most accurate and the most biased at the same time, and classic performance metrics can only identify the former.

In this article, I propose an encoder-decoder bridge diagnostic tool that allows for task-specific error decomposition analysis to aid with LLM selection and specification. The bridge takes the representations of a frozen RoBERTa encoder, passes them through a small trained projection, and feeds them to a frozen open-weight decoder that makes the classification decision. Through it, we can distinguish between two sources of LLM error: the \textit{difficulty} of a text itself, which models and human coders alike naturally disagree on and misclassify, and the model's own \textit{priors}, which may influence its classification decisions beyond what the text itself supports. This distinction matters in downstream analyses because the two sources of error behave differently. On the one hand, difficulty is less likely to be systematically associated with other variables, and when it is, it can be measured and controlled for. On the other, model priors can bias downstream coefficients in the direction of the model's expectations, and these biases are difficult to observe and quantify. Models with similar performance metrics may have different error structures with specific prior-induced biases. This is most concerning in cases where an LLM-measured variable is used as a dependent variable in a statistical model, and the model's own priors may be correlated with the explanatory variables, leading to biased estimates and a higher likelihood of false positives (type-I errors). 

The LLM bridge helps separate the two sources of error by allowing us to analyze the independent contribution of the encoder and the decoder to the final output. Encoders like RoBERTa turn a text into a numeric representation and require fine-tuning on training data to gain the ability to annotate a particular set of texts. Decoders, on the other hand, are expected to produce annotations from prompt instructions and at most a few examples. The core of the bridge is a trained projection layer that allows decoders to process encoder-derived representations as input.\footnote{Note that the encoder representation needs to be specially projected to the decoder because (1) they have different number of dimensions (RoBERTa-large has 1,024 while decoders have upwards of 4,096) and (2) they have different tokenizers. I describe how I build the projection in the section ``The Encoder-Decoder Bridge Architecture.''}  In the bridge, the annotation comes from two inputs, the embeddings derived from a frozen encoder (not fine-tuned) and the frozen decoder's priors --- the only part of the bridge that is trained is the projection layer. The bridge architecture allows three key comparisons bearing on annotation \textit{error} and \textit{downstream bias}. First, we can compare the results from the bridge to fine-tuned RoBERTa, to a decoder fine-tuned with QLoRA on the same labeled data, and a set of eight prompted decoders without any fine-tuning (the standard approach). Second, we can keep the encoder representations and the projection to the decoder, but replace the decoder with a \textit{random} one, i.e. a set of meaningless numbers in place of the pretrained weights. The random decoder bridge makes annotation decisions without priors, so its errors reflect the difficulty of the texts themselves. It also provides the baseline against which we can detect the effect of a pretrained decoder's priors beyond text difficulty. Third, we can substitute the decoder for a different one (from Mistral to Gemma, for instance) and keep the encoder fixed (RoBERTa), so that any change in the bridge's errors comes from the new decoder. This approach isolates the independent effect of each decoder's priors.  

I decompose LLM error across four main tasks: nostalgia in European political party rhetoric \citep{muller2024nostalgia}, fake news detection \citep{cheng2021rumor}, US Supreme Court opinions \citep{strother2024taking}, and civility in US state legislatures \citep{gervais2019parties}. Across all tasks, the decomposition analyzes (1) whether the bridge inherits the decoder's errors; (2) whether model error is correlated with the groups compared in downstream analyses after controlling for text difficulty; and (3) how much of the bias in downstream coefficients is due to difficulty or model priors. For the final civility task, I also conduct a party-cue swap test (4) to directly isolate model priors, replacing every party cue with its counterpart (Republican/Democrat, GOP/Dems, conservative/liberal, including inside Twitter handles) and leaving the rest of the text the same. The correct label is also unchanged, so that any change in the model's annotation reflects solely its priors. I run downstream statistical tests across all tasks.

There are three findings and an important corollary that affect how we deploy LLMs discipline-wide. First, across tasks, prompted decoders read and annotate selectively where they hold a prior about a group, even when controlling for text difficulty. For instance, in the swap test, texts that mention Democrats are more likely to be considered \textit{uncivil} by decoders. In the replication of \citet{muller2024nostalgia} cultural conservatism analysis, every model reproduces the finding that culturally conservative parties use more nostalgic language, but the estimated effect varies widely by model --- prompted Gemma 3's downstream coefficient is 60\% larger than fine-tuned RoBERTa's (0.200 against 0.124). Second, fine-tuning with a gold label training set does not erase the decoder priors learned during pretraining. QLoRA fine-tuning and the bridge remove most of the gaps across groups that prompted decoders show in the labeled sample, but they do not erase the prior itself. In the swap test, the annotations from nearly all configurations using pretrained decoders change in the same direction. Mentioning Democrats instead of Republicans in a tweet raises the probability of an uncivil label by 0.087 for the QLoRA-tuned Mistral, by 0.081 for the Mistral bridge, and by 0.054 for prompted Mistral. Five of the other seven prompted decoders show similar effects (0.041 to 0.106). For fine-tuned RoBERTa and the random-decoder bridge, on the other hand, the swap has no effect, so the probability of an uncivil label is unaffected by the party mentioned in the text. This result points to decoder pretraining as the source of the prior. Third, the bridge uncovers a key finding that a model can pass the validation stage and still be biased. A model's ordinary mistakes, driven by difficulty, are noise that push the estimate toward zero, but errors from \textit{priors} are systematic and can bias the effect upward. When the two effects offset each other, the model's final estimate matches the one averaged from the human labeled gold sample, making the model appear unbiased when it is not. In the misinformation task, prompted Mistral 7B overstates the coefficient by 0.101. That figure is what is left after two larger errors offset. Errors made at the same rate in every group lower the coefficient by 0.161, and errors that differ across groups raise it by 0.262. 

The important corollary relates to Design-based Supervised Learning \citep{egami2023imperfect}, a strong tool to correct bias in downstream coefficients derived from LLM measures. DSL combines the model's annotations with human labels for a random sample of the texts under study, and it corrects the coefficient based on the difference between the two. This difference is the overall bias, which is what remains after the two errors described above offset each other. A small overall bias can therefore hide two large errors, and this has two consequences. First, a close match between the two coefficients does not mean a precise correction. DSL builds the correction text by text, from every disagreement between the model and the human coders, so a model that mislabels many texts yields wide confidence intervals even when its coefficient is close to the human one \citep{timonedabook}. Second, DSL corrects one coefficient and leaves the annotations as they are, so the priors remain in any other use of the data. The choice of model therefore matters even when a valid correction, such as DSL, follows.

\section*{The Encoder–Decoder Divide in Political Text Classification}

Over the past few years, an encoder-decoder divide has emerged in applied LLM research in political science. Encoder-based transformer models such as BERT and RoBERTa produce rich bidirectional contextual representations of text and perform well when categories are syntactically and substantively complex \citep{timoneda2025bert, timonedabook, osnabrugge2023cross, laurer2024less}. On the other side are decoder-only architectures such as GPT, Claude, or Llama, which can classify text through prompting with no labeled examples by tapping into their vast stored pattern knowledge from pretraining \citep{timonedabook, heseltine2024large, burnham2025stance}. Both forms of LLMs have strengths and limitations that the literature has increasingly documented \citep{timoneda2025bert, halterman2025codebook, timonedabook}.

Encoder models excel at capturing the linguistic structure of text. The representations they build from words reflect subtle distinctions in meaning.\footnote{I say words for introductory simplicity, but the article will refer to \textit{tokens} as the units of text that LLMs process.} For example, with well-curated training data, encoders can separate a violent political demonstration from a riot, or identify covert forms of racism in texts that seem like mere disagreements \citep{davila2026machines}. However, they are limited to the information present in their training data and the texts they process. Their training does not imbue them with broader knowledge about the world stored as textual patterns and probabilities in the weights.

Decoder-based LLMs, by contrast, have access to stored linguistic patterns thanks to the much larger amounts of data on which they are trained, spanning news, academic writing, government documents, and others. To put this into perspective, one of the best-performing and largest encoders, RoBERTa-large, was trained on 160 gigabytes of text, while Llama 4, the latest decoder for which we have reliable specifications, was trained on 160 \textit{terabytes} of text, approximately one thousand times more \citep{metalama2025llama4, abdullah2025evolution}.\footnote{The size of 160TB of text is the conversion of 40 trillion tokens at 4 bytes per token.} These models can reason about political concepts with impressive sophistication. \citet{gilardi2023chatgpt} published an influential piece showing that ChatGPT outperformed Amazon Mechanical Turk crowd workers on several annotation tasks at roughly a thirtieth of the cost. The implications seemed profound: if an LLM could annotate text with no training data at all, the labor-intensive process of building labeled datasets might become unnecessary. Subsequent work explored this promise across a range of applications. \citet{burnham2025stance} examined stance detection, \citet{heseltine2024large} argued that LLMs could substitute for human experts in political text annotation, and \citet{wu2023large} used LLMs to estimate politician ideology in a zero-shot setting. \citet{mellon2024do} found accuracy comparable to human annotators when coding open-ended survey responses.

Yet a growing body of work shows the limitations of decoder-based annotation. \citet{halterman2025codebook} show that off-the-shelf LLMs struggle to follow detailed codebooks and annotate texts based on precise category definitions. \citet{wang2024selecting} find that fine-tuned RoBERTa with as few as 1,000 labeled examples outperforms prompted GPT models across multiple political science classification tasks. \citet{timonedabook} show that encoders outperform all tested decoders in more complex tasks provided the model has access to sufficient training data. \citet{egami2023imperfect} demonstrate formally that the classification errors LLMs produce, even when accuracy appears high, can propagate into severe bias in downstream regression analyses. 

The literature has identified several strategies to bridge the encoder-decoder divide. \citet{halterman2025codebook} and \citet{chae2025large} demonstrate that supervised fine-tuning of LLMs through techniques like QLoRA can substantially improve their classification accuracy, but at considerable computational cost and with the risk of degrading the model's general capabilities. \citet{burnham2025debate} propose smaller and more computationally efficient domain-specific encoders, which require significant task-specific training. Others have explored using LLMs to generate synthetic training data for encoder models, either to balance underrepresented categories \citep{timoneda2025synthetic} or to bootstrap training sets from scratch \citep{halterman2025synthetically}. Prompting strategies that let the model keep a record of its own earlier annotations also raise the performance of prompted decoders \citep{timoneda2025memory, timoneda2026rolling}. Recent work also shows that there is a risk of biased coefficients: encoders and decoders misclassify different documents, and the same regression can return different, even opposite-signed, coefficients depending on which architecture produced the measure \citep{timoneda2026, barrie2024replication, egami2023imperfect}. What remains unknown is why. An encoder and a decoder differ in architecture, pretraining data, scale, and training objective all at once, so comparing their outputs from the outside can establish that their errors differ but not which of their unique characteristics is responsible. No existing design can answer the question of where LLM measurement error comes from.

\section*{Two Main Sources of LLM Measurement Error}

An important part of the problem is that LLM measurement error has multiple sources. Here I will highlight the two central ones: text \textit{difficulty} and model \textit{priors}. Difficulty is a property of texts that contain too little information to clearly settle a label. It results in natural disagreement between models and human annotators and it is unavoidable in any measurement. A benign form of this error is that the texts themselves may be difficult to evaluate on their own due to their language, confusing humans and LLMs alike. We have traditionally used Krippendorff's alpha for human inter-coder reliability, and we can now do the same with LLMs. A more problematic version of difficulty is when a text does not fit neatly within a specific category. Lack of separability is one of the key issues in measurement but can be mitigated with well-developed codebooks \citep{timoneda2026}. In general, \textit{difficulty} is an inherent part of measurement, by humans or machines, and the focus should be on making sure its errors are not systematically correlated with group or category membership.

Conversely, bias from model \textit{priors} is a significant problem because they are correlated with groups and concepts by definition. Decoder LLMs are trained using self-supervised learning on enormous amounts of text data.\footnote{Self-supervised learning refers to the model using no human labels during training and learning to optimize the weights on its own over many iterations using only known next tokens, which the text itself supplies.} The Transformer learns to predict the next token in a sequence based on all the text it sees during training, and it stores the pattern knowledge in the weights. Think of weights as parameters in a regression necessary to produce a given predicted value -- here, the predicted values are parts of words, or tokens.\footnote{For a comprehensive discussion of decoder model training, see \citet{timoneda2025synthetic} and \citet{timonedabook}.} The issue is that textual patterns in the weights reflect how concepts are discussed in the training data \citep{walker2025chatgpt, feng2023pretraining, motoki2024more, timoneda2026audit}. A model holds a prior about a certain group or concept when its annotations shift for that group beyond what the text can justify. For instance, imagine a model trained on data that, on average, reflects more positive ideas about Democrats and their integrity and capacity to govern than Republicans. The model will pick up on this hypothetical Democratic-leaning bias pattern during training and store it in the weights. Then, when the model is asked to produce an output during inference, it will tend to favor Democrats over Republicans, both implicitly and explicitly, because its own weights are biased toward Democrats. As a result, the model may call an attack on Democrats uncivil more readily than the same attack on Republicans. This is only one example of the many forms of bias that stem from model priors. 

Understanding error and how it affects measurement is crucial, as the quality of LLM labels directly affects the validity of the conclusions drawn from them \citep{knox2022testing, egami2023imperfect}. Telling apart these two sources of error matters because difficulty shrinks coefficients toward zero when errors are uncorrelated with covariates, but model priors can inflate coefficients and yield more type-I errors (false positives) when model priors are in line with theoretical expectations. Accuracy and agreement metrics measure only total error and cannot explain its source. Validation does not reveal the different error types, either. We need a new instrument to capture how model priors affect measurement and downstream coefficients. The encoder-decoder bridge architecture does precisely that.

\section*{The Encoder-Decoder Bridge Architecture}

The core idea behind the encoder-decoder bridge architecture is to combine both encoders and decoders to determine which of the two is responsible for each error a model makes. Encoder models like RoBERTa produce high-quality representations of text but, once fine-tuned, classify only as a function of the human labels. Decoder LLMs bring their own knowledge to every text but receive it only as raw tokens, without the benefit of the encoder's representations and labeled data. The bridge connects the two Transformer architectures by projecting the encoder's representation into the decoder's embedding space, so that the decoder makes the classification decision conditional both on the encoder's signal and on whichever of its own priors the prompt and the text activate. The encoder and decoder weights remain frozen during bridge training, and only the projection links them. The decoder can be modified or replaced with the encoder representations unchanged. Swapping one pretrained decoder for another, with the encoder and training procedure unchanged, attributes whatever changes in the errors to the modified decoder. The bridge can also be built using a decoder with random weights, which yields classifications that only use the encoder's signal, so its errors are good proxies for text difficulty. Comparing the bridge with the same decoder using zero- or few-shot prompting shows how much of the decoder's own error pattern survives after adding the encoder representations. Therefore, we can use all these bridge configurations to decompose model error, comparing them to a fine-tuned RoBERTa model, a QLoRA-tuned decoder, and a set of standalone prompted decoders. Doing so allows us to separate the error due to text difficulty from the error due to model priors.

To the author's knowledge, the machine learning literature has never applied this approach to connect a text encoder to a text decoder. It has in computer vision, where the authors of LLaVA \citep{liu2023llava} used a simple projection layer to connect a frozen image encoder to a frozen language model, and the language model was able to answer questions about images even though it had never been trained on images at all. Thus the two models operated in different representational spaces through a simple projection, with the image encoder using vectors of 1,024 dimensions and the language model of 4,096 in the 7B model and 5,120 in the 13B. A linear layer, later upgraded to a two-layer MLP in LLaVA 1.5 \citep{liu2024improved}, was sufficient to align the two --- in short, the image and language models spoke different languages and the projection translated between them. The bridge projection below does the same for RoBERTa's 1,024 and Mistral 7B's 4,096 dimensions. BLIP-2 \citep{li2023blip2} and Flamingo \citep{alayrac2022flamingo} explored related ideas with more complex bridging mechanisms, but LLaVA's simplicity proved remarkably effective. 

The bridge architecture I propose in this article has three components, each with a distinct role. The first is a frozen RoBERTa-large encoder, which produces a sequence of token embeddings with 1,024 dimensions for each input text. I average the token embeddings across the sequence into a single vector that summarizes the text's linguistic content. For short texts, such as manifesto sentences with a median length under 30 words, this pooling captures all essential information. For longer texts, such as Supreme Court opinion paragraphs, I instead chunk the token sequence into four segments and average the token embeddings for each segment separately. This solution yields four vectors of 1,024 dimensions that preserve meaning and most of the positional structure.

The second component is the projection layer. This is a small neural network of two layers that translates RoBERTa's 1,024-dimensional vector into a vector legible to the decoder. Mistral, for instance, requires a vector with 4,096 dimensions in its 7B version and one with 5,120 in the 24B model.\footnote{Formally, the network is a two-layer multilayer perceptron (MLP) with a GELU activation between the layers, 1,024 $\rightarrow$ 2,048 $\rightarrow$  4,096. For Gemma 3 12B, the required vector dimensions are 3,840.} The projection consists of a 1,024-to-2,048 layer followed by a 2,048-to-4,096 layer. The total parameter count is approximately 10.5 million. To put this in perspective, the frozen RoBERTa encoder has 355 million parameters and the frozen Mistral decoder has 7.25 billion for its 7B version. So the projection represents only 0.14\% of the combined model size and holds no priors of its own. It is also the sole trained component, as the original encoder and decoder are always frozen in the Bridge architecture.

The third component is a frozen decoder LLM. In this article, I use Mistral 7B and provide a parallel test with Gemma 3.\footnote{The exact versions are Mistral-7B-Instruct-v0.3 and gemma-3-12b-it. Both are loaded in 4-bit quantization, which stores each weight in four bits instead of sixteen and cuts GPU memory by roughly three quarters; the 7B model's weights take about 4.5 GB in 4-bit, and the full bridge trains on a single 24 GB consumer GPU.} The projected encoder representation is placed \textit{ahead of} the full text prompt, which is the same prompt, word for word, that prompted LLMs receive in zero-shot or few-shot prompting. In more technical terms, these additional representations are ``soft tokens'': vectors of the same size as a word's embedding that contain valuable information but are not tied to a specific word or part of a word.\footnote{They are `soft' precisely because the decoder cannot link them directly to a token inside its own vocabulary.} The information they carry is the encoder's embedding of the text, which is the only input included in the bridge that a standard prompted decoder does not have. The decoder reads these soft tokens like it would any other token in its vocabulary. It processes the combined sequence of soft tokens and prompt tokens through its full transformer stack. I then extract the logits at the last position for the label tokens, where the decoder predicts its first output word (the label, in annotation tasks). The label with the highest score is the final annotation for a given text input. Note that training adjusts only the bridge's projection, which is trained on the human-labeled sample. The encoder and decoder are never touched.\footnote{Cross-entropy loss on the label-token scores at the last position; AdamW, learning rate 5e-5, batch size 16, gradient clipping at 1.0, eight epochs fixed from pilot loss curves before the main runs, no epoch or checkpoint selection on the test fold. The recipe is the same for every task and decoder.} The procedure is effectively identical when Gemma 3 replaces Mistral 7B as the decoder.\footnote{The only minor differences are vector length (Gemma 3 requires vectors of 3,840 dimensions) and scaling. Gemma 3 scales its token embeddings by a large constant before processing them, so the soft token is multiplied by the same factor (460) to enter at the same magnitude as the decoder's own tokens. Without this, the decoder would barely register the soft token because it would be too small in magnitude compared to the surrounding tokens.} 

\section*{How the Bridge Separates the Sources of LLM Error}

In this section, I explain \textit{how} the bridge architecture can help distinguish the sources of model error, especially the role of learned model priors in decoder LLM output. I first show how encoders and decoders process text differently and then describe the models I compare the bridge with and the common procedures to train and test all of them. I close with the main hypotheses. 

The encoder and decoder architectures themselves have structural differences in how they process input text that impact how they annotate texts. First is directionality. Encoder models such as RoBERTa are bidirectional and represent each token using the full context of the sequence, both before and after it. If RoBERTa encodes a Supreme Court paragraph, for instance, a verb such as `held' is represented in light of both the legal authority that precedes it and the factual application that follows it. In this way, the encoder captures relational structure in the full sequence of text, that is, how different parts of the passage are organized in relation to each other. Conversely, autoregressive decoders are unidirectional and build representations strictly from left to right. This means that each token's attention can only focus on what came before it in the sequence. Due to its architectural constraints, a decoder cannot represent ``held'' using the words that follow it, only what came before. As a result, encoders and decoders produce inherently different representations of the same passage, with the encoder adding information that the decoder lacks. For the purpose of analyzing error, different representations also mean the two are likely to succeed and fail on different texts.

The second structural factor is the training objective. Encoders learn by predicting masked tokens in training sequences, and build representations from text before and after the masked token to help with the prediction. Over repeated iterations in training, encoders learn grammatical and lexical patterns, storing them in weights and applying them during inference \citep[see][]{timoneda2025bert}.\footnote{This training procedure is known as masked language modeling (MLM), in which a share of the tokens in each training sequence (15\% in BERT) is hidden and the model learns to predict the true words using the tokens on both sides \citep{devlin2019bert}. RoBERTa refines MLM and adds ten times more text during training, improving performance considerably \citep{liu2019roberta}. For an account of MLM and what it implies for political text classification, see \citet{timoneda2025bert} and \citet{timoneda2025mask}.} When an encoder is fine-tuned for annotation, a new classification layer is trained on the human labels, which adjusts every weight in the model toward them. This means that the labels and the texts themselves are decisive on the final annotation output. As described earlier, decoders work differently using Next Token Prediction (NTP), which stores learned patterns about what is likely to follow what during training. At annotation time, the model's expectations on what a sequence is likely to represent come much more into play for decoder predictions. In other words, a decoder annotates by predicting the next word, using the same weights that store its expectations about what usually follows. For instance, when a text is more difficult to classify, the decoder taps into its own expectations rather than relying on the text itself. That is, decoders bring \textit{priors} to the annotation that fine-tuned encoders do not.

To understand how encoders and decoders contribute to LLM annotation error, I create a version of the bridge architecture in which a randomly initialized decoder replaces a pretrained one. The random decoder has the same architecture as Mistral 7B, with the same embedding dimension, attention heads, and vocabulary but fully \textit{random weights} --- that is, random numbers that are not the product of pretraining and have no stored patterns about language, politics, or facts about the world. This version of the bridge takes in the soft tokens derived from the encoder and the projection followed by the full text prompt. The projection for this bridge is trained from scratch, with the same folds, optimizer and epoch budget as the pretrained bridge, so that the only difference is decoder pretraining. Without priors, the only factor that can produce correct labels is the encoder's signal in the soft tokens, and errors will be due to the difficulty of the text itself. I use the random-decoder bridge's per-text error rate as a proxy for text difficulty.\footnote{A per-text error rate is the share of the ten training runs in which a model or architecture mislabels that text. The random-decoder bridge is the natural proxy for difficulty because it is the bridge's own counterfactual, sharing with it the frozen encoder, the projection, and the prompt, and removing only the decoder's pretraining. A fine-tuned RoBERTa model is the alternative proxy for text difficulty, but it is one of the tested models and differs from the bridge in many dimensions, not just one.} The main text uses a random decoder with 32 layers, the depth of Mistral 7B, and Appendix B.2 reports the swap test with a smaller 4-layer version of the random decoder.

For each task, I compare the bridge against three sets of baselines. The first is the encoder baseline, RoBERTa, which shows how a model annotates based on the human labels and the text without strong priors. The second baseline is a QLoRA-fine-tuned Mistral 7B, which represents the standard approach to supervised fine-tuning of a decoder \citep[see][]{halterman2025codebook, chae2025large}. I train QLoRA on all tasks using the same data splits to ensure fair comparison. When compared with the bridge, which freezes the decoder, the QLoRA baseline shows how fine-tuning affects decoder classification and the role of model priors. The third baseline is the set of prompted LLMs --- decoder models that classify text through prompting alone without any fine-tuning or bridge architecture. The models are Mistral 7B, Mistral Small 24B, Qwen3.5 9B, Gemma 3 12B, Gemma 4 12B, Llama 4 Scout, GPT-5.4-mini and GPT-5.4.\footnote{Two of these models, Mistral 7B and Gemma 3 12B, are also used as decoders inside the bridge architectures. Using the same decoder is what makes the bridge and the prompted model results comparable.} For each task (see next section), I use the same prompt as in all bridge variants and set temperature at zero. The prompted LLM baselines capture the effect of priors on the annotation decision.\footnote{Unlike the bridge, the prompted models generate their answer as text, from which the specific label is extracted.} Together with the random-decoder bridge, this combination of baseline conditions makes it possible to distinguish between the two sources of LLM annotation error, text difficulty and model priors. Table \ref{tab:conditions} shows the full set of testing specifications across encoders, bridge versions, and prompted decoders.

\begin{table}[!h]
    \centering
    \small
\begin{tabular}{p{3.1cm} p{3.4cm} p{3.6cm} p{1.5cm} p{1.5cm}}
\toprule
Condition & Encoder & Decoder & Trained on labels & Decoder prior \\
\midrule
RoBERTa fine-tuned & RoBERTa-large, all weights trained & none & yes & no \\[3pt]
QLoRA 7B & none & Mistral 7B, adapters trained & yes & yes, trained \\[3pt]
Bridge 7B & RoBERTa-large, frozen & Mistral 7B, frozen & projection only & yes, frozen \\[3pt]
Bridge Gemma 3 & RoBERTa-large, frozen & Gemma 3 12B, frozen & projection only & yes, frozen \\[3pt]
Random-decoder bridge & RoBERTa-large, frozen & Mistral 7B architecture, random weights & projection only & no \\[3pt]
Prompted (8 models) & none & each model, frozen & no & yes \\
\bottomrule
\end{tabular}

    \caption{\small The full set of testing conditions}
    \label{tab:conditions}
    \begin{minipage}{\linewidth}
    \vspace{4pt}\footnotesize
    \textit{Note:} Every supervised condition is trained and tested on the same folds. The random-decoder bridge has neither labels acting on a decoder nor a pretrained decoder, so its errors reflect text difficulty alone; RoBERTa adds labels without a decoder; the prompted models add a decoder without labels; the bridge and QLoRA have both, with the decoder frozen in the first and trained in the second.
    \end{minipage}
\end{table}

The testing follows the same protocol for all the variants in Table \ref{tab:conditions}. All supervised models (RoBERTa, QLoRA, and the bridges) use ten-times repeated five-fold cross-validation (CV), with folds redrawn randomly before each CV run.\footnote{Seeds set to 10-21, one for each of the repeated runs, and identically across conditions so that every model sees exactly the same folds. The number of training epochs was fixed using pilot runs for each condition before the main runs. Every fold trains for the fixed number of epochs, with scoring occurring only once at the end of the run. This ensures that I never pick the best-scoring epoch on the test fold. Degenerate folds, which failed to train properly, were restarted under a fixed rule set before the main runs for all models equally. Every restarted fold is flagged in the replication files and none is dropped from the analysis.} This approach, common in the literature, yields ten out-of-sample predictions for each text, making final estimates much more accurate and providing a measure of variance \citep[see][]{timoneda2025bert}. The unit of analysis across all four tests is the text. The inheritance and selectivity tests use the per-text error rate, which is the share of wrong predictions for a text among the ten outputs. The swap and coefficient tests use the share of the ten outputs that assign the positive label. I report the F1 score across models but performance is not the main focus, error is. For the prompted models, I produce a single set of annotations at temperature zero, as previous work shows that variance across classifications is negligible in those conditions \citep{timoneda2026}.

\subsection*{Hypotheses}

The argument so far yields three hypotheses. The first is that priors affect annotations. A decoder learns associations between groups and attributes during pretraining, and when it is prompted to annotate a text it draws on them as well as on the text itself.

\begin{quote}
\textbf{(H1)} Prompted decoders annotate texts associated with particular groups differently, beyond what the difficulty of the texts explains.
\end{quote}

\noindent The second hypothesis concerns what training on the labels can change. Training teaches a model the task and can correct part of what a prior gets wrong, but it does not erase what the decoder learned in pretraining. A model without a pretrained decoder has no such priors to begin with.

\begin{quote}
\textbf{(H2)} Training on the labels does not remove decoder priors. The priors persist in models that combine a pretrained decoder with labeled data (QLoRA and the bridge), and they are absent in models without a pretrained decoder (fine-tuned RoBERTa and the bridge with a random decoder).
\end{quote}

\noindent The third hypothesis concerns downstream analysis. The two sources of error affect a regression in different ways. Errors that come from difficulty are largely unrelated to the groups a study compares and pull its estimates toward zero. Errors that come from priors fall on particular groups and can push the estimates away from zero. Because the two work in opposite directions, they can offset in the sample used for validation.

\begin{quote}
\textbf{(H3)} Decoder priors bias the downstream estimates of group differences. The bias of prompted decoders is larger than that of models trained on labeled data, and it comes from differential errors across groups of interest, not from lower accuracy alone.
\end{quote}

\section*{Data and Four Applications}

I apply the bridge to four annotation tasks. Each one pairs a human-labeled sample with a grouping that a substantive study would compare, and each lets a prior show itself in a different way: through the party behind a text, the type of claim, the genre of a document, and an explicit party cue. Three of the tasks also add a test the others lack: a replication of a published result on a full corpus, a held-out population, and an experiment. Table \ref{tab:tasks} summarizes them.

\begin{table}[!h]
\centering
\caption{\small The four tasks}
\label{tab:tasks}
\small
\begin{tabular}{p{2.0cm} p{4.0cm} p{2.9cm} p{2.9cm} p{3.0cm}}
\toprule
Task & Texts and labels & Groups compared & Downstream model & Added test \\
\midrule
Nostalgia & 600 manifesto sentences; nostalgic if 3 of 4 coders agree (151) & Nationalist party family & nostalgic $\sim$ party group + region & Replication on 1,195,743 sentences (1,648 manifestos) \\[3pt]
Misinformation & 3,000 claims; fake, true, undetermined (1,000 each) & Cure claims; China claims; tweets & fake $\sim$ claim type + length & 4,118 held-out claims (64.6\% fake) \\[3pt]
Supreme Court & 2,205 paragraphs; five functions; majority of 2--4 coders & Opinion type & value $\sim$ opinion type + length &  \\[3pt]
Civility & 2,076 tweets; uncivil if 2 of 3 coders agree (534) & Party named in the tweet & uncivil $\sim$ names Democrats (against Republicans) + length & Party swap on 594 tweets \\
\bottomrule
\end{tabular}

\begin{minipage}{\linewidth}
\vspace{4pt}\footnotesize
\textit{Note:} Supreme Court paragraphs: application 788, facts 741, law 484, values 105, order 87; standard errors clustered by case. The swap test is repeated on the 1,560 tweets on which all coders agree (Appendix B.3). The nostalgia prompt includes six labeled examples, which are excluded from the analysis of the prompted models.
\end{minipage}
\end{table}

The first task is detecting nostalgic rhetoric in party manifesto sentences from 24 European countries \citep{muller2024nostalgia}. Nostalgia in political discourse refers to rhetoric that idealizes a past era and implicitly or explicitly argues for returning to it. It is a subtle concept that relies on framing and context more than on specific keywords. \citet{muller2024nostalgia} find that nationalist and culturally conservative parties use it most, which makes party the natural grouping: a model that expects nostalgia from the right will find more of it there. Only 20 nostalgic sentences in the labeled sample come from nationalist parties, so I also re-measure nostalgia in all 1.2 million sentences of their corpus with six of the models and re-estimate their manifesto-level regressions.

The second task is COVID-19 misinformation detection \citep{cheng2021rumor}, where each claim is fake, true or undetermined. A misinformation study asks which kinds of claims tend to be false, so the groups are three claim types that I fixed before running any model: claims about cures, claims that mention China, and claims that come from tweets. The 4,118 claims outside the labeled sample serve as a held-out population. The models trained on the sample annotate them, and I run the downstream test there at the data's real base rates.

The third task is paragraph function classification in U.S. Supreme Court opinions \citep{strother2024taking}. Several of the five categories are semantically close. The difference between an application paragraph and a law paragraph, for example, rests not on subject matter but on rhetorical function: whether the court is stating a legal principle or applying it to the facts of the case. The grouping is the type of opinion. Dissents are where a reader expects appeals to values, so a model with that expectation will find values there whether or not a paragraph contains them. I compare paragraphs from dissenting opinions with paragraphs from majority opinions.

The fourth task is incivility in tweets on U.S. state legislative politics \citep{gervais2019parties, timoneda2025bert}. Here party enters as an explicit word in the text, which allows an experiment the other tasks do not. For each of the 654 tweets that name a party, I create a twin in which every party reference is replaced by its counterpart and nothing else changes.\footnote{Of these, 60 tweets name both parties. They are left out of the analysis, because exchanging both names does not change which parties a tweet mentions. The swap test uses the remaining 594 tweets, 387 that mention Republicans and 207 that mention Democrats (see Appendix B.1).} The human label is the same for both versions, so any difference in how a model annotates a tweet and its twin comes from the party named.\footnote{The prompted models received a general definition of incivility rather than the coders' original instructions. This can lower their accuracy but does not affect the swap test, which compares each model with itself.}

Two methodological notes apply across tasks. First, cross-validation only produces annotations for texts in the labeled sample, but the corpus replication and the held-out claims lie outside it. For those, I train each supervised model once on the full labeled sample, with the same settings and the same fixed number of epochs as in cross-validation, and that model then annotates the new texts. The prompted models need no training and annotate them directly. Second, all four tests are estimated with linear regression, so that coefficients read as differences in proportions. Standard errors are clustered by manifesto and by case, because sentences from one manifesto and paragraphs from one case are not independent, and are heteroskedasticity-robust for claims and tweets. Confidence intervals for the bias in downstream coefficients come from a bootstrap that resamples whole manifestos in the nostalgia task, whole cases in the Supreme Court task, and single texts in the other two.

\section*{Methods and Descriptive Evidence}

The bridge's key advantage is that it reveals the sources of annotation error --- \textit{where} a model errs and \textit{why} --- and how it affects downstream analyses. I run four tests to evaluate error across LLMs, and I group them into two types of evidence. The first is \textit{internal} evidence, which reveals that biased annotations come from the model's priors and not the text itself. The second is \textit{downstream} evidence, which shows the effect that annotation error has on regression analyses that use the annotations.

For internal evidence, I run two tests. The first examines whether the bridge inherits the errors of its associated decoder --- that is, whether it misclassifies the same texts that the prompted decoder does, after controlling for difficulty.\footnote{I measure the difficulty of a text with the share of the ten cross-validation runs in which the bridge with a random decoder misclassifies it. This model has no pretrained decoder and therefore carries no decoder priors, so its errors serve as a proxy for how hard a text is to classify. See the section ``How the Bridge Separates the Sources of LLM Error.''} This \textit{inheritance} test captures the association between bridge and prompted decoder errors. Equation~\ref{eq:inherit} shows the estimated regression, 

\begin{equation}
e_i^{\text{model}} - e_i^{\text{RoBERTa}} = \alpha + \delta\, p_i + \gamma\, e_i^{\text{random}} + \lambda' L_i + \varepsilon_i ,
\label{eq:inherit}
\end{equation}

\noindent where $e_i^{\text{model}}$ is the share of the ten cross-validation runs in which a trained model, the bridge or QLoRA, misclassifies text $i$, and $e_i^{\text{RoBERTa}}$ is the same share for fine-tuned RoBERTa. The term $p_i$ is the share of the eight prompted models that misclassify the text, $e_i^{\text{random}}$ is the same share of runs for the bridge with a random decoder, and $L_i$ is a set of indicators for the label that the human annotators gave the text. The coefficient $\delta$ captures inheritance: how much more the model's errors, compared with RoBERTa's, fall on the texts that prompted models misclassify. The coefficient $\gamma$ captures difficulty, and $\lambda$ accounts for the fact that the prompted models' errors are concentrated in particular classes. I estimate the regression for the bridge and for QLoRA. H2 predicts that $\delta$ is positive for both. Since the bridge's projection is trained on the task labels, errors that carry over from the decoder to the bridge indicate that training on the labels does not override what the decoder learned in pretraining. The second test is an experiment on the civility task that \textit{swaps} the name of a political party mentioned in the texts (Democrat or Republican) and keeps the rest the same. Any change in the annotations can only come from the model itself, not the text. This swap test yields causal evidence for the role of priors in model output. 

For downstream evidence, I conduct two tests. The first test captures \textit{selectivity}. It probes whether model errors are correlated with groups in the data used for analysis. For instance, in the nostalgia task, I take the sentences that the human coders marked as nostalgic and test whether a model is more likely to recognize them when they come from a nationalist party than from another party, controlling for difficulty. Any difference that remains after this control points to a model's priors about specific groups of interest in the data. Notice that the \textit{swap} test above is an experiment about the internals of the model, while the \textit{selectivity} test explicitly links model error with specific substantive groups in downstream analysis. The second test captures the bias in \textit{downstream coefficients}. I estimate the same regression twice, once with the model's annotations as the outcome and once with the human-labeled gold data. The difference between the two resulting coefficients is the bias \citep{egami2023imperfect}. Equation~\ref{eq:decomp} splits this bias into two parts,
\begin{equation}
\beta_{\text{model}} - \beta_{\text{gold}} \;=\; \underbrace{\big[(r - f)\,\beta_{\text{gold}} - \beta_{\text{gold}}\big]}_{\text{attenuation}} \;+\; \underbrace{\big[\beta_{\text{model}} - (r - f)\,\beta_{\text{gold}}\big]}_{\text{differential}},
\label{eq:decomp}
\end{equation}

\noindent where $\beta_{\text{model}}$ and $\beta_{\text{gold}}$ are the coefficients obtained with the model's annotations and with the human labels, $r$ is the model's recall, and $f$ is its false-positive rate. The attenuation term is the bias the model would have if its errors were unrelated to the groups being compared. The differential term is what remains, and it differs from zero only when errors fall systematically on some groups. H3 predicts that the bias is larger for prompted decoders than for models trained on the labels, and that it comes from the differential term, not from attenuation alone. These two tests are connected. Errors unrelated to the groups being compared are noise and shrink the coefficients, but errors that fall systematically on some groups can inflate them. The selectivity test checks whether error falls systematically on some groups, and the coefficient test measures how much of the resulting bias comes from each type of error.

\begin{figure}[!h]
\centering
\includegraphics[width=\textwidth]{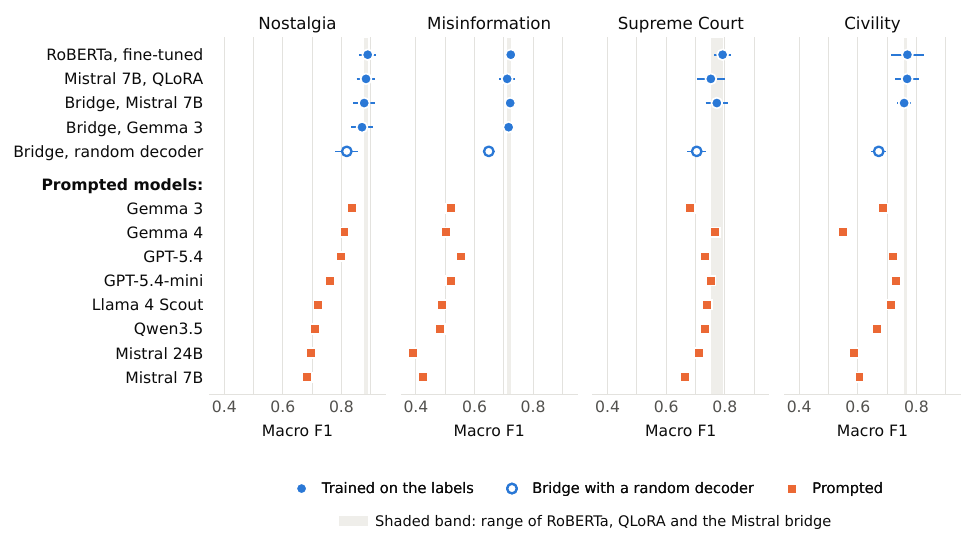}
\caption{Classification performance by model and task (macro F1).}
\label{fig:performance}
\medskip
\begin{minipage}{\textwidth}
\footnotesize \textit{Note:} For models trained on the labels, points are means across the 50 cross-validation folds and bars show one standard deviation. Prompted models annotate each text once and have no bars. The shaded band marks the range of fine-tuned RoBERTa, QLoRA, and the Mistral bridge. The Gemma 3 bridge is run on the nostalgia and misinformation tasks only.
\end{minipage}
\end{figure}

Before introducing the evidence from the four main tests, I present some descriptive evidence about the inner workings of the bridge architecture and how it performs compared to standalone encoders and decoders. RoBERTa encodes the input text as an embedding, which the projection layer converts into one (or more) soft tokens. The decoder then reads these tokens together with the prompt and produces a classification. First, Figure \ref{fig:performance} shows that the bridge performs as well as the fine-tuned models. The bridge models using Gemma 3 and Mistral 7B closely approximate the performance of fine-tuned RoBERTa and the QLoRA-fine-tuned decoder (Mistral 7B). On every task, these models are within 0.04 of one another in macro F1. While model annotation performance is not the focus of this article, it is important to establish that the bridge performs well, so that any differences observed in the analysis cannot be attributed to the bridge being a weaker classifier. Second, the pretrained decoder contributes to bridge performance, as the random-decoder version of the bridge underperforms the main Mistral bridge specification by 0.06 to 0.09 on every task. Even with a random decoder, the bridge reaches 0.818 on nostalgia against 0.877 with Mistral, showing that the encoder embeddings affect the classification to a large extent. Third, the figure also shows that prompted decoders perform below fine-tuned models and bridge models across all tasks, on average. The gap is largest on the nostalgia and misinformation tasks. Only in the Supreme Court task does the best prompted decoder, Gemma 4, perform as well as the fine-tuned models and the bridge.

\section*{Results}

\subsection*{Internal Evidence: Inheritance}

\begin{table}[!b]
\centering
\small
\setlength{\tabcolsep}{3pt}
\begin{tabular}{>{\raggedright\arraybackslash}p{4.3cm} r@{.}l r@{.}l r@{.}l r@{.}l}
\toprule
 & \multicolumn{2}{c}{Nostalgia} & \multicolumn{2}{c}{Misinformation} & \multicolumn{2}{c}{Supreme Court} & \multicolumn{2}{c}{Civility} \\
\midrule
\multicolumn{9}{l}{\textit{A. Errors shared with the prompted models}} \\[4pt]
RoBERTa, fine-tuned & 0&125\st{*} (0.051) & 0&114\st{***} (0.015) & 0&229\st{***} (0.022) & 0&341\st{***} (0.032) \\
Mistral 7B, QLoRA & 0&216\st{***} (0.051) & 0&178\st{***} (0.013) & 0&296\st{***} (0.018) & 0&389\st{***} (0.029) \\
Bridge, Mistral 7B & 0&274\st{***} (0.056) & 0&245\st{***} (0.013) & 0&277\st{***} (0.018) & 0&484\st{***} (0.029) \\[4pt]
QLoRA minus RoBERTa & 0&090\st{**} (0.030) & 0&065\st{***} (0.013) & 0&067\st{***} (0.020) & 0&048\st{} (0.031) \\
Bridge minus RoBERTa & 0&149\st{***} (0.044) & 0&131\st{***} (0.015) & 0&049\st{*} (0.019) & 0&143\st{***} (0.035) \\
\midrule
\multicolumn{9}{l}{\textit{B. Exchanging the decoder: Gemma 3 bridge relative to Mistral bridge}} \\[4pt]
Prompted Gemma 3 & 0&088\st{**} (0.031) & 0&040\st{***} (0.008) & \multicolumn{2}{c}{--} & \multicolumn{2}{c}{--} \\
Net of the other seven prompted models & 0&094\st{*} (0.040) & 0&042\st{***} (0.011) & \multicolumn{2}{c}{--} & \multicolumn{2}{c}{--} \\
\bottomrule
\end{tabular}
\caption{Inheritance test: coefficient $\delta$ from Equation~\ref{eq:inherit}.}
\label{tab:inheritance}

\medskip
\begin{minipage}{\textwidth}
\footnotesize \textit{Note:} In Panel A, each cell is the coefficient on the share of the eight prompted models that misclassify a text. In the first three rows, the outcome is the model's error rate on that text. In the last two rows, the outcome is that error rate minus the error rate of fine-tuned RoBERTa, which is $\delta$ in Equation~\ref{eq:inherit}. In Panel B, the outcome is the error rate of the Gemma 3 bridge minus that of the Mistral bridge, and each cell is the coefficient on the error of prompted Gemma 3, alone and with the errors of the other seven prompted models added. All regressions control for the error rate of the bridge with a random decoder and for the human label. Standard errors in parentheses, clustered by manifesto (nostalgia) and by case (Supreme Court) and robust otherwise. The Gemma 3 bridge is run on the nostalgia and misinformation tasks only. $^{*}p<0.05$, $^{**}p<0.01$, $^{***}p<0.001$, two-sided.
\end{minipage}
\end{table}

I begin with internal evidence. The inheritance test results in Table~\ref{tab:inheritance} show strong support for H2: the bridge model using a given decoder inherits the decoder's errors, despite the bridge having access to RoBERTa embeddings and a projection trained on the task labels. Specifically, I compare the Mistral bridge, the prompted decoders, and fine-tuned RoBERTa (encoder-only). For each task, I run a regression in which the outcome variable is the difference between the RoBERTa's and the bridge's error rates for each classified text --- the bridge's error rate on that text \textit{minus} RoBERTa's. The main predictor is the share of the eight prompted models that misclassify that text. I also add the human label as a control and the error rate of the random-decoder bridge to account for difficulty. Panel A of Table~\ref{tab:inheritance} shows that the bridge makes more of these errors than RoBERTa on all four tasks. On nostalgia, the bridge's error rate is 27.4 percentage points higher on a sentence that all eight prompted models misclassify than on one that none of them misclassifies, a statistically significant result at the 0.001 level. The RoBERTa encoder, on the other hand, sees an increase of only 12.5 points in its error rate in texts that all decoders get wrong, compared to texts that all decoders classify correctly. Therefore, the bridge's errors mirror the errors of prompted models much more closely than RoBERTa's do --- by a difference of 14.9 points. On the other tasks, this difference is 13 points on misinformation, 14 on civility and 5 on Supreme Court texts.\footnote{The supporting information reports these regressions without the label control and without the difficulty control. The bridge's coefficients remain distinguishable from zero on all four tasks in every version except civility when both controls are removed.}

\begin{figure}[!b]
\centering
\includegraphics[width=\textwidth]{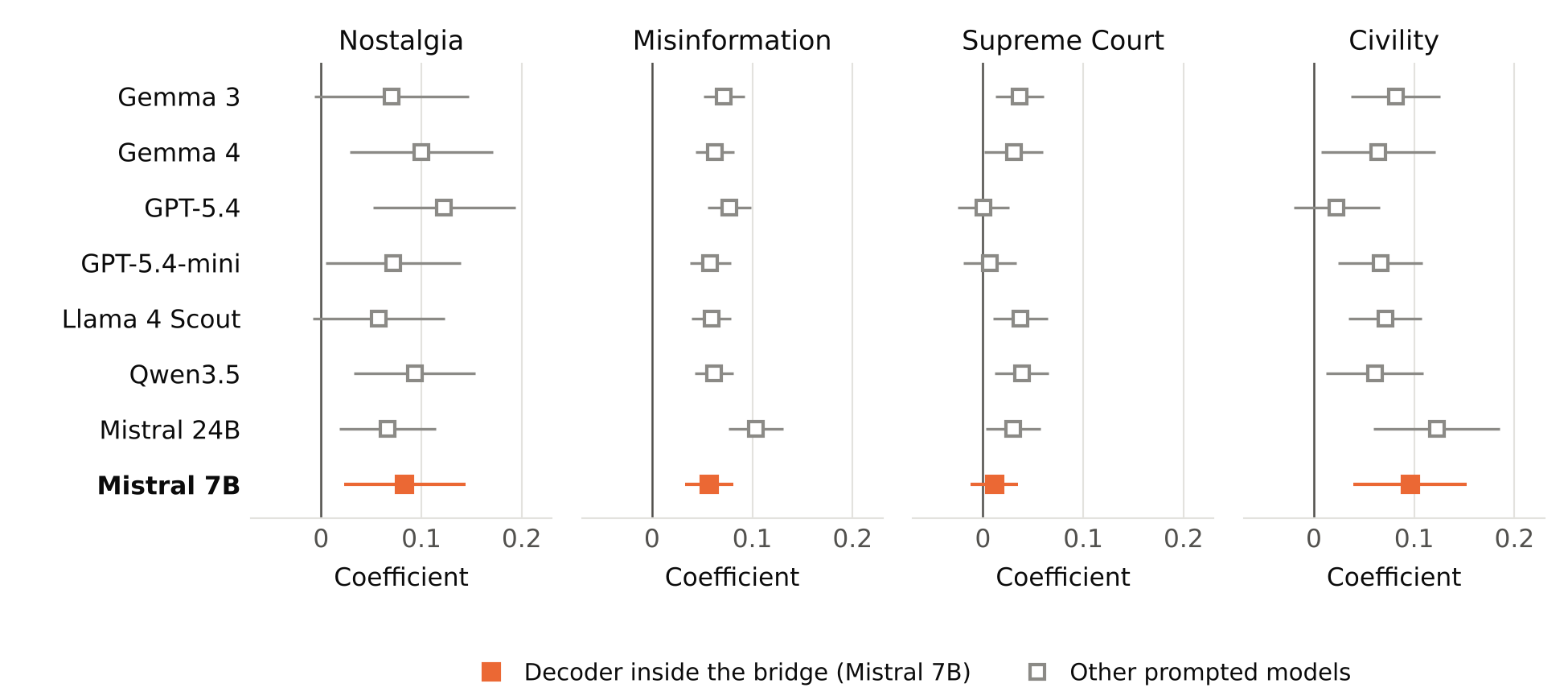}
\caption{Errors the bridge shares with each prompted model, beyond those RoBERTa shares.}
\label{fig:inheritance}
\medskip
\begin{minipage}{\textwidth}
\footnotesize \textit{Note:} The outcome is the error rate of the Mistral bridge minus that of fine-tuned RoBERTa on each text. Each point is the coefficient on one prompted model's error, from a separate regression that controls for difficulty and the human label. Bars are 95\% confidence intervals.
\end{minipage}
\end{figure}

Figure~\ref{fig:inheritance} shows that the pattern does not depend on any single prompted model. The bridge's coefficient is positive for all eight prompted models on every task, and distinguishable from zero in 26 of the 32 cases. QLoRA, which also contains Mistral, shows the same pattern. Its coefficients are positive on all four tasks, distinguishable from zero on three, and smaller than the bridge's on three. Therefore, decoders share similar error structures, as previous work has found \citep{timoneda2026}, and the bridge models inherit the main decoder's error structure. QLoRA-fine-tuned decoders also show similar error patterns compared to the prompted decoder without fine-tuning. These results begin to reveal the important role that decoder model priors play in final annotations, using patterns from pretraining over textual information to make many labeling decisions.

I run a second inheritance test to check whether the errors come from the specific decoder inside the bridge model. I replace Mistral with Gemma 3 in the bridge and keep the same RoBERTa encoder, the labels, the folds and the training unchanged. If the bridge's errors come from the decoder, the Gemma 3 bridge should do worse than the Mistral bridge on the texts that prompted Gemma 3 misclassifies. I find that it does. On nostalgia, the two bridges err equally often on the sentences that prompted Gemma 3 classifies correctly (5.6\% and 5.4\%). On the sentences it misclassifies, the Gemma 3 bridge errs 40.6\% of the time and the Mistral bridge 34.9\%, a statistically significant difference. Panel B reports the corresponding estimates, 0.088 on nostalgia and 0.040 on misinformation, and they hold when the errors of the other seven prompted models are added to the regression (0.094 and 0.042).\footnote{On nostalgia, one of the other seven models, Mistral 24B, also has a positive coefficient (0.073, $p = 0.037$), which I cannot explain. No other prompted model does on either task.} These results support H2, as a decoder that is frozen and connected to a projection trained on the labels still influences the annotation errors of the model. 

\subsection*{Internal Evidence: The Political Party Swap Test}

The inheritance test shows evidence of an association, and the party swap adds causal evidence. This experiment on the civility task swaps the labels for Republican and Democratic parties in the texts and measures the share each model labels as uncivil. Specifically, I take the tweets that mention one of the two parties and replace every mention with the corresponding mention of the other party, so that Republicans becomes Democrats, GOP becomes Dems, and the reverse. Nothing else in the tweet changes, and the human label stays the same. There are 387 tweets that mention Republicans and 207 that mention Democrats.\footnote{The labels are from `Republican' to `Democrat' or `Democratic'; from `GOP' to `Dems' or `Democrats'; and viceversa. In 161 of the tweets that mention Republicans, the swap replaced GOP with DEMS in capital letters. The results for the prompted models hold when these tweets are labeled again with Dems in normal case (see Appendix B.4).} Every model then labels both versions of each tweet. For the models trained on the labels, the labels come from the cross-validation runs, so a model only labels tweets it did not see in training. The outcome is the change in the share of tweets labeled uncivil between the swapped version and the original. Because the two versions differ only in the party mentioned, a model that responds only to what a tweet says should show no change. 

\begin{figure}[!h]
\centering
\includegraphics[width=\textwidth]{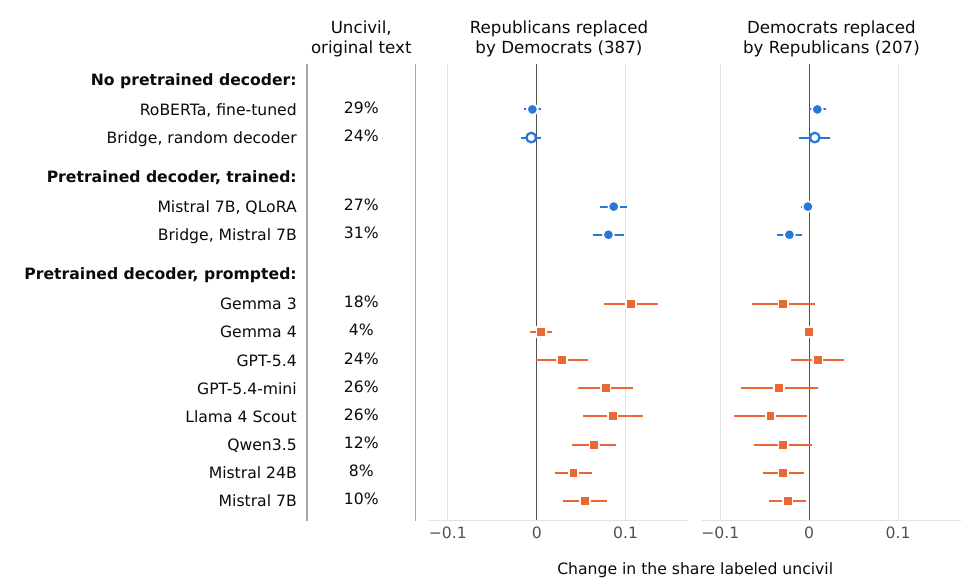}
\caption{Party swap: change in the share of tweets labeled uncivil when the party mentioned is exchanged.}
\label{fig:swap}
\medskip
\begin{minipage}{\textwidth}
\footnotesize \textit{Note:} Points are the change in the share of tweets labeled uncivil between the swapped text and the original. Bars are 95\% confidence intervals. \textit{Trained} models are trained on the labels, and their shares average the ten cross-validation runs. Prompted models label each version once.
\end{minipage}
\end{figure}

The results in Figure~\ref{fig:swap} show that decoder priors about groups affect annotations, supporting H1 and H2. Most models with a decoder (prompted, QLoRA or the Bridge) label the same tweet as uncivil more often when it mentions Democrats than when it mentions Republicans, while the models without a pretrained decoder do not (RoBERTa and the random decoder Bridge). Fine-tuned RoBERTa labels 29.7\% of the tweets as uncivil before the swap, its baseline share, and 29.2\% after replacing Republicans with Democrats.\footnote{The first column of Figure~\ref{fig:swap} gives each model's baseline share across all 594 tweets. The shares in the text are computed separately for the 387 tweets that mention Republicans and the 207 that mention Democrats, so they can differ from that column.} For the bridge with a random decoder, the two shares are 25.8\% and 25.2\%. The prompted decoders behave differently. Six of the eight models label a greater share of tweets as uncivil when Democrats are mentioned, with increases ranging from 4.1 to 10.6 percentage points, all of which are statistically significant at the 0.05 level. The largest change is for Gemma 3, which labels 15.2\% of the tweets as uncivil when they mention Republicans and 25.8\% when the same tweets mention Democrats. As expected, the reverse swap moves the labels in the opposite direction, although by a smaller amount and only three of the models show statistically significant changes. The two exceptions in both swaps are GPT-5.4 and Gemma 4. GPT-5.4's baseline share is 23.8\% and it labels 12\% more texts as uncivil --- an increase significant at the 0.1 level ($p = 0.055$). Gemma 4, for its part, has a strong majority-category tendency and labels fewer than 5\% of the tweets as uncivil before and after either swap.
 
Importantly, the two models that combine a pretrained decoder and fine-tuning, QLoRA and the Bridge, behave much like the prompted decoders. Their baseline shares are within about two points of RoBERTa's, so fine-tuning does yield better balance, as expected. However, their labels change significantly as a function of the party named in the text. QLoRA labels 27.6\% of the tweets as uncivil when they mention Republicans and 36.3\% when the same tweets mention Democrats, a highly significant change of 31.5\%. The bridge goes from 31.8\% to 39.8\%, or 25\% more. Prompted Mistral 7B, the decoder the two models share, also increases significantly from 9.3\% to 14.7\%, or 58.1\% more. In the reverse swap, the bridge's share falls from 30.7\% to 28.5\%, which is also statistically significant, and QLoRA's does not change (25.2\% and 25.1\%).

These results are not driven by differences in the human labels themselves. The human annotators coded 35.7\% of the tweets that mention Republicans as uncivil, and 34.3\% of those that mention Democrats. Also, RoBERTa and the random-decoder bridge use the same labels as QLoRA and the bridge, and do not change their labels when the party is swapped. The changes come from the pretrained decoder. The bridge and the random-decoder bridge provide the clearest point of comparison: both models share the same architecture and encoder embeddings, and they differ in whether the decoder's weights are pretrained and in the training settings of the projection described above. Those settings have no plausible link to the party named in a tweet, so the pretrained decoder weights account for the change in the bridge's labels. The swap therefore supports H1, since prompted decoders annotate the same text differently depending on the party it mentions. It also supports H2, since training does not override what the decoder learned in pretraining, whether the decoder's weights are updated on the labels, as in QLoRA, or kept frozen behind a trained projection, as in the bridge.

\subsection*{Downstream Evidence: Selectivity Test}

The selectivity test captures whether model annotations correlate with substantive groups of interest in downstream analysis, holding difficulty constant. As in the inheritance test, the error rate of the random-decoder bridge measures difficulty. For example, in the nostalgia task, I test whether a given model misses more classifications on nostalgic sentences from nationalist parties than from all other parties, or viceversa. When a model's errors vary by group at equal difficulty and RoBERTa's do not, the difference points to priors learned during pretraining. In the nostalgia task, I compare sentences from nationalist parties with sentences from all other parties, as in the original article. In the misinformation task, I compare claims about cures with all other claims.\footnote{The supporting information reports the other two groups defined for this task before the analysis, claims about China and claims from tweets.} In the Supreme Court task, I compare paragraphs from dissenting opinions with paragraphs from majority opinions, and in the civility task, tweets that mention Democrats with tweets that mention Republicans. In each case, I take only the texts that the human annotators coded as positive (nostalgic sentences, false claims, value paragraphs, and uncivil tweets) and compare the share that a model misses in each group.

\begin{figure}[!h]
\centering
\includegraphics[width=\textwidth]{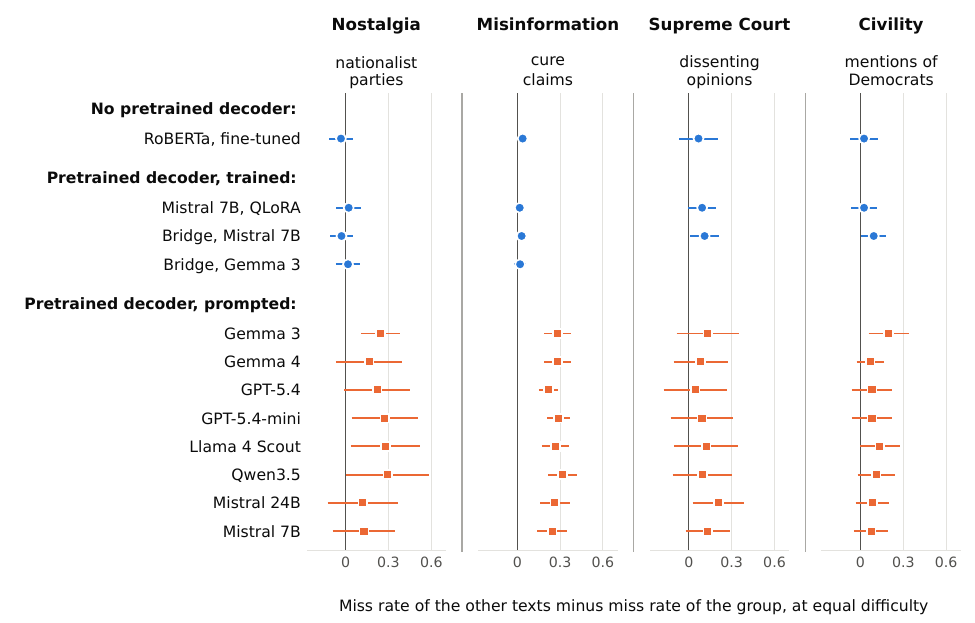}
\caption{Selectivity test: difference in miss rates between a group's texts and other texts, at equal difficulty.}
\label{fig:selectivity}
\begin{minipage}{\textwidth}
\footnotesize \textit{Note:} Among texts the human coders marked as positive, points are the miss rate of the other texts minus the miss rate of the group, controlling for the error rate of the random-decoder bridge. Bars are 95\% confidence intervals. The groups are nostalgic sentences from nationalist parties (20, against 128 from other parties), false claims about cures (96, against 904), value paragraphs in dissenting opinions (49, against 32 in majority opinions), and uncivil tweets that mention Democrats (71, against 138 that mention Republicans). Standard errors are clustered by manifesto in the nostalgia task and by case in the Supreme Court task. The random-decoder bridge is not shown because its error rate is the difficulty control. The Gemma 3 bridge was trained on the nostalgia and misinformation tasks only.
\end{minipage}
\end{figure}

Figure~\ref{fig:selectivity} shows the results for one group in each of the four tasks. Across all tasks, at least one of the models shows a statistically significant association between the annotations and the group. In two tasks, nostalgia and misinformation, the effect is consistent across all prompted decoders. The results are strongest in the misinformation task, where every prompted model misses fewer false claims about cures than other false claims. Prompted Gemma 3, for example, misses 25.0\% of the false cure claims and 54.5\% of the other false claims. At equal difficulty, the eight prompted models miss false cure claims between 22 and 32 percentage points less often, and every difference is statistically significant. For RoBERTa, QLoRA and the two bridges, the difference is between 2 and 4 points, at least five times smaller than for any prompted model. It is statistically significant for RoBERTa and the Mistral bridge. RoBERTa has no pretrained decoder, so this small difference cannot come from decoder priors. It more likely reflects features of cure claims that the difficulty measure does not capture. The prompted models show a general reluctance to call a claim false, leading to more error. One third of all claims are false, but these models label only between 13\% and 30\% of all claims as false. They also label between 33\% and 73\% of the false claims that are not about cures as true or unverified. 

The nostalgia task shows the same pattern. The prompted models label too few sentences as nostalgic, and the nostalgic sentences they miss are mostly those from non-nationalist parties --- they miss between 33\% and 70\% of them. Prompted Gemma 3 misses 32.8\% of the nostalgic sentences from other parties and only 5\% of those from nationalist parties. At equal difficulty, all eight prompted models recognize nostalgia more often when it comes from nationalist parties, by between 12 and 29 points. These estimates are less precise, because only 20 of the 148 nostalgic sentences come from nationalist parties, and the difference is statistically significant for four of the eight models. For the models trained on the labeled data, the differences are of 3 points or less in either direction, and none is statistically significant. In both tasks, then, errors are not random in the prompted models. They apply the label more readily to one group and not the other, which indicates that priors about the groups themselves play a role in final annotation decisions. The models trained on the labels show almost none of this pattern.

The other three comparisons show that selectivity does not appear for every group. For false claims about China, which the supporting information reports (Appendix C.3), the prompted models show no consistent difference. The models trained on the labels miss these claims about 6 points more often than other false claims, a statistically significant difference. RoBERTa shows the same 6-point difference, so the change cannot come from a pretrained decoder, and it more likely reflects features about these claims that the difficulty measure does not capture. In the Supreme Court task, every estimate points the same way: value paragraphs are recognized more often in dissenting than in majority opinions, by similar amounts for trained and prompted models, and only two of the eleven differences are statistically significant. The test does not separate the models there. In the civility task, all eight prompted models recognize uncivil tweets more often when they mention Democrats than when they mention Republicans, which is the direction of the swap test. However, the difference is statistically significant only for Gemma 3 among prompted models. Among the models trained on labeled data, only the Mistral bridge shows a statistically significant difference of 9 points, and RoBERTa and QLoRA do not.

These results support H1, as prompted decoders recognize false cure claims and nationalist nostalgia more often than other texts of equal difficulty. They do not support H2. With the exception of the bridge in the civility task, the models that combine a pretrained decoder with training on the labels behave like RoBERTa. Prompted Gemma 3 has differences of 28 and 24 points on cure claims and nationalist parties, and the bridge built on the same decoder has differences of 2 points on both. Training on the labels therefore removes most of the selectivity that prompting produces. The inheritance and swap tests show that the decoder's priors are still present in these models. 

\subsection*{Downstream Evidence: Downstream Coefficients Test}

Following the logic of \citet{egami2023imperfect}, this test probes the extent to which annotations from different models yield biased downstream coefficients. But it also adds a novel decomposition that helps us better understand the source of the downstream bias. It separates attenuation from differential error: bias from errors that a model makes at the same rate in every group, and bias from errors that it makes at different rates across groups. For each task, this coefficient test estimates the same regression twice. For text $i$,
\begin{equation}
y_i = \alpha + \beta G_i + \gamma Z_i + \varepsilon_i,
\label{eq:downstream}
\end{equation}
where $y_i$ equals one if the text is positive and zero otherwise, $G_i$ equals one if the text belongs to the group of interest, and $Z_i$ is a control. The coefficient $\beta$ measures how much more common positive texts are in the group than in other groups. I estimate the model by ordinary least squares, first with the human labels as the outcome and then with the labels of each model.\footnote{For the models trained on the labels, the outcome in the labeled samples is the share of the ten cross-validation runs in which the model labels the text as positive. The prompted models label each text once.} Bias from model annotations is defined as the difference between the two estimates of $\beta$.

The groups are the ones used in the selectivity test. In the nostalgia task, the outcome is whether a sentence is nostalgic, the group is the nationalist parties, and the controls are indicators for the region of Europe (594 sentences). In the misinformation task, the outcome is whether a claim is false, the group is claims about cures, and the control is the length of the claim. In the Supreme Court task, the outcome is whether a paragraph is a value paragraph, the group is dissenting opinions, compared with majority opinions, and the control is the length of the paragraph (1,960 paragraphs). In the civility task, the outcome is whether a tweet is uncivil, the group is tweets that mention Democrats, compared with tweets that mention Republicans, and the control is the length of the tweet (594 tweets). Confidence intervals come from 2,000 bootstrap draws, which resample whole manifestos in the nostalgia task and whole cases in the Supreme Court task.

\begin{figure}[!ht]
\centering
\includegraphics[width=\textwidth]{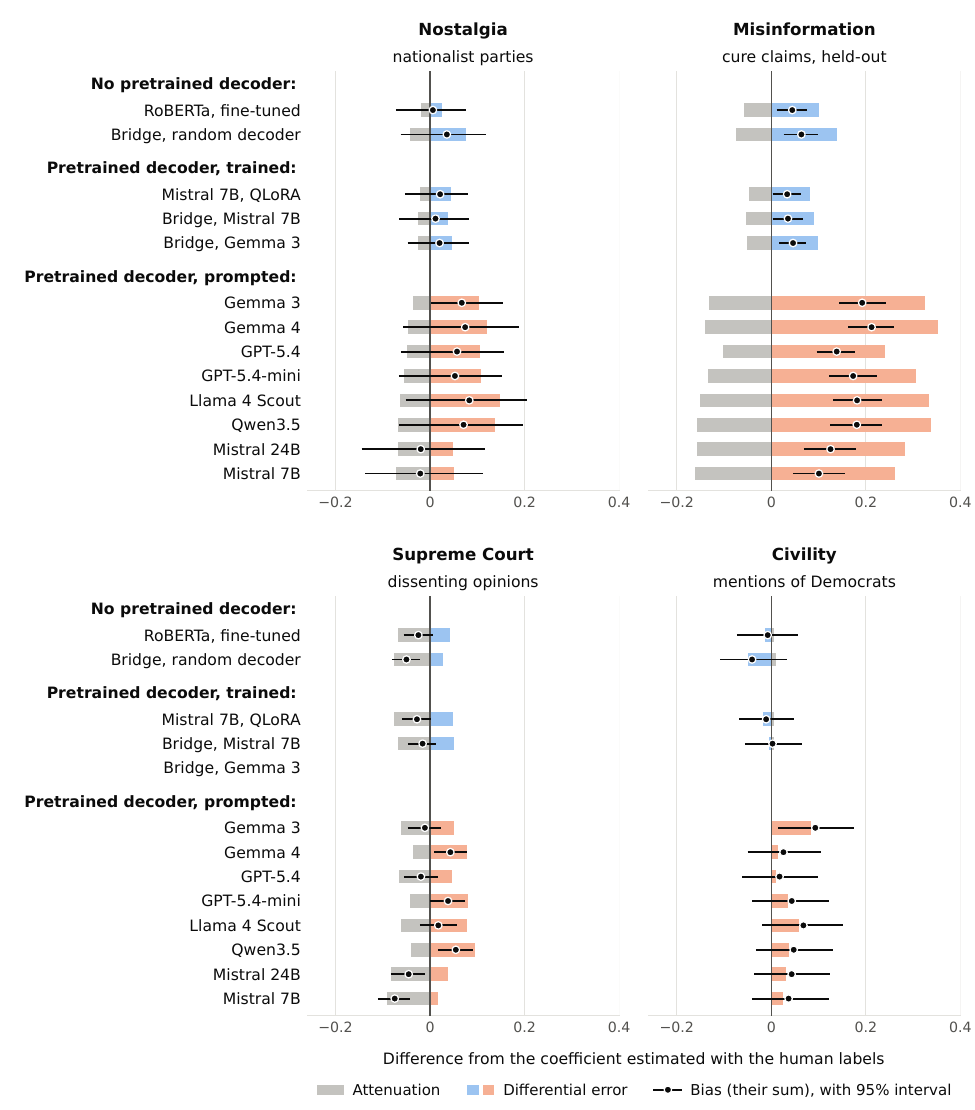}
\caption{Coefficient test: attenuation, differential error and bias in the coefficient.}
\label{fig:coefficients}
\vspace{0.1cm}
\begin{minipage}{\textwidth}
\footnotesize \textit{Note:} Points are the bias: the coefficient on the group with the model's labels minus the coefficient with the human labels, with 95\% bootstrap intervals. The two bars start at zero and sum to the bias. Gray is attenuation, the bias expected if the model erred at the same rates inside and outside the group; color is differential error, the remainder. Coefficients with the human labels: nationalist parties 0.102 (594 sentences), cure claims 0.213 (4,116 held-out claims, 65\% false, against one third in the labeled sample), dissenting opinions 0.114 (1,960 paragraphs), mentions of Democrats against Republicans $-0.014$ (594 tweets). The Gemma 3 bridge was trained on two tasks only.
\end{minipage}
\end{figure}

Figure~\ref{fig:coefficients} shows the main results of this test across the four tasks. The estimates, shown in black with their corresponding 95 percent confidence intervals, reflect the difference between regression coefficients from models using data labeled by the LLM variant and a model using solely data from human labels. The results are telling and match the literature: for many of the tasks, LLM annotations yield biased downstream coefficients when compared to models using a human-labeled gold sample. This is starkest in the misinformation task, but several models over- or underestimate coefficients across all tasks. DSL from \citet{egami2023imperfect} is a strong option to correct for these biases, but it may result in wider confidence intervals, and an ensemble approach may be preferable \citep{timoneda2026, timonedabook}.

The figure shows an even more important insight about downstream error: do models make mistakes at the same rate across groups in the analysis? The horizontal bars separate between attenuation and differential error, which bias downstream coefficients in different directions. Attenuation (gray bars) comes from errors that a model makes at the same rate in every group, as when it misclassifies harder texts regardless of the group to which they belong. Such error tends to bias coefficients downward, toward zero. Differential error (orange bars) is more pernicious, as it biases coefficients in the direction of one of the two groups in the analysis, and usually upward (in our regression set up). To calculate these errors, we look at model recall, the share of the truly positive texts that a model labels as positive. When a model misses positive texts at the same rate in both groups, the gap between the groups as reflected in the coefficient looks smaller than it is. If the model, say, catches half of the positive texts in each group, a true gap of 20 points becomes 10. That is attenuation. By contrast, when a model codes more of the positive texts in one group than in the other, that group looks more positive than it actually is relative to the other. The gap between the groups can then be reflected in larger (or smaller) coefficients that do not correspond to the underlying truth about the groups. That is differential error.\footnote{Differential error also arises when one group's texts are easier to classify, which is why the models without a pretrained decoder show some of it. The prompted models' excess over those models is what points to priors.} 

Take an example from prompted Gemma 3 on the nostalgia task, which illustrates both errors. With the human labels, nostalgic sentences are about 10 points more common among nationalist parties than among other parties. Gemma 3 catches 71\% of all nostalgic sentences, so on accuracy alone it would report a gap of about 7 points. But it identifies 95\% of the nostalgic sentences from nationalist parties and only 67\% of those from other parties, and this pushes its estimate up to 17 points. RoBERTa, by comparison, codes 92\% and 87\% nostalgic texts correctly by group, and the gap it yields is 11 points. The texts themselves therefore explain little of Gemma 3's gap in recall, as the selectivity test also showed. The two errors add up to the overall bias.

The four panels in Figure~\ref{fig:coefficients} show a consistent pattern: models trained on the data tend to produce less biased downstream coefficients. The positive biases of the prompted models are strongest in the misinformation and nostalgia tasks, where they are larger than those of the models without a pretrained decoder.\footnote{The latter's coefficient differences do not reach conventional levels of statistical significance for the prompted decoders, but that is largely due to the lower sample size, as the signal remains strong and consistent for most models.} On these tasks, the models are both less accurate, which leads to greater levels of attenuation, and carry their group-related priors into the annotation, leading to more differential error. In the Supreme Court task, three of them overestimate it and two underestimate it. For RoBERTa, QLoRA and the bridges with a pretrained decoder, both errors are smaller and the bias does not exceed 5 percentage points in any panel. As in the selectivity test, QLoRA and the bridge behave like RoBERTa. These results support H3, most clearly in the misinformation task. The bias of the prompted decoders is larger than that of the models trained on the labeled data, and it comes from errors that differ across groups, not from lower accuracy alone.

Importantly, because these two error types usually point in opposite directions, they can cancel each other out. Take prompted Mistral 7B in the misinformation task, which yields a positive overall bias of 0.101. Its differential error when identifying cure-related false claims versus all other claims is 0.262, while its attenuation error is $-0.161$. The difference is the overall bias, 0.101, but in fact this figure underestimates the overall level of bias. There can be situations in which equally large levels of attenuation and differential bias cancel each other out completely, yielding model coefficients from LLM measures that match those from human labels exactly, but in fact have high levels of underlying bias.\footnote{The labeled sample of the misinformation task is such a case. There, prompted Gemma 3's attenuation ($-0.177$) and differential error (0.192) almost cancel and leave a bias of 0.015, while on the held-out claims its bias is 0.192 (see Appendix D.3).} A small or non-existent bias in a validation sample, therefore, does not show that a model's errors are harmless. When using prompted decoders, it is crucial that researchers also check whether a model's error rates differ between the groups being compared in the downstream analysis.

The choice of model can also change the size of a published estimate. In the replication of \citet{muller2024nostalgia} on the 1.2 million sentences of their manifesto corpus, every model reproduces the finding that culturally conservative parties use more nostalgic language, but the coefficient is 0.124 with fine-tuned RoBERTa and 0.200 with prompted Gemma 3, a statistically significant difference. There are no human labels for this corpus, so the comparison shows that the estimate depends on the model (see Appendix D.5). In this case, the difference does not affect the finding, but it does affect the substantive significance of the result. In other cases, it may lead to a false positive.

\section*{Conclusion}

The four tests in this article provide one account of the origins of LLM annotation error and its downstream effects. The main premise is that decoders carry priors about groups of interest, and that training them on labeled data does not erase these priors. I propose a bridge architecture that projects encoder representations onto a decoder, which allows us to compare how each model contributes to annotation bias. I find that the bridge and QLoRA models inherit the errors of the prompted decoders --- for instance, both label a tweet as uncivil 8 to 9 percentage points more often when it names Democrats as opposed to Republicans. However, training the projection or fine-tuning the decoder does remove most of the effect of priors on downstream analyses. In the misinformation and nostalgia tasks, the models trained on the labels miss positive texts at nearly the same rate in each group, with differences of 4 points or less against 12 to 32 for the prompted decoders. The bias in their coefficients does not exceed 5 percentage points in any task. The prompted decoders, by contrast, overstate a coefficient of 0.213 by between 0.10 and 0.21 on misinformation claims, and perform unpredictably in the other tasks. Moreover, different errors can cancel each other out, yielding a coefficient that appears unbiased in validation tests but is not.

Three recommendations follow. First, when labeled data exist, researchers should train a bridge or fine-tune an encoder or decoder on them. A fine-tuned encoder, QLoRA and the bridge all keep downstream bias small. Second, researchers who prompt a decoder should report its recall and false-positive rate for each group they compare, and not only its accuracy. This prevents the validation sample from hiding two errors that cancel out. Third, when the group is named in the text, performing a validation swap test, as shown in this article, captures directly whether the model responds differently to different groups. These checks come before corrections such as design-based supervised learning \citep{egami2023imperfect}, which adjusts a coefficient using human labels from a random sample of the data. Without a stricter approach to error, we risk that our conclusions about parties, courts, legislators and other substantive issues may reflect LLM priors and expectations, not what the texts themselves state.

\vspace{1cm}

\pagebreak

\setstretch{1}

\bibliography{llm_bibliography}
\bibliographystyle{apsr-etal}

\clearpage
\setcounter{table}{0}\renewcommand{\thetable}{A\arabic{table}}
\setcounter{figure}{0}\renewcommand{\thefigure}{A\arabic{figure}}
\setcounter{equation}{0}\renewcommand{\theequation}{A\arabic{equation}}
\setlength{\parskip}{6pt}

\begin{center}
{\Large Supporting Information}
\end{center}

\section*{A. Inheritance test}

\subsection*{A.1 Variables and specification}

The unit of analysis is the text. For a model trained on the labels, the error rate on a text is the share of the ten cross-validation runs in which the model misclassifies it. A prompted model annotates every text once, so its error on a text is either zero or one. The share of prompted models that misclassify a text is the mean of these indicators across the eight prompted models. The main specification is
\begin{equation}
e_i^{\text{model}} - e_i^{\text{RoBERTa}} = \alpha + \delta\, p_i + \gamma\, e_i^{\text{random}} + \lambda' L_i + \varepsilon_i ,
\end{equation}
where $p_i$ is the share of prompted models that misclassify text $i$, $e_i^{\text{random}}$ is the error rate of the bridge with a random decoder, which measures difficulty, and $L_i$ is a set of indicators for the category that the human coders assigned to the text.

The human label is included because the errors of prompted models are concentrated in one category on two of the tasks. Prompted Mistral 7B, for example, misclassifies 68\% of the nostalgic sentences and 2\% of the other sentences, and 78\% of the uncivil tweets and 3\% of the civil ones. Without the label, the share of prompted models that err would largely indicate the category of a text. With it, texts are compared within the same category. Section A.2 reports all results without this control.

Table~\ref{tab:a-samples} describes the samples. On nostalgia, the six sentences used as examples in the prompt are excluded, which leaves 594 of the 600 labeled sentences.

\begin{table}[!ht]
\centering
\caption{Samples used in the inheritance test.}
\label{tab:a-samples}
\small
\setlength{\tabcolsep}{3pt}
\begin{tabular}{lrrrrrrr}
\toprule
 & & & & \multicolumn{4}{c}{Mean error rate (\%)} \\ \cmidrule(l){5-8}
Task & Texts & Clusters & Share (\%) & RoBERTa & QLoRA & Bridge & Random \\
\midrule
Nostalgia & 594 & 396 & 15.7 & 8.5 & 8.9 & 8.9 & 12.5 \\
Misinformation & 3,000 & -- & 50.1 & 27.7 & 28.5 & 27.7 & 34.8 \\
Supreme Court & 2,205 & 2,020 & 26.4 & 15.8 & 17.9 & 17.6 & 23.4 \\
Civility & 2,076 & -- & 20.8 & 16.4 & 16.2 & 17.9 & 22.4 \\
\bottomrule
\end{tabular}

\medskip
\begin{minipage}{\textwidth}
\footnotesize \textit{Note:} Clusters are manifestos (nostalgia) and cases (Supreme Court). \textit{Share} is the share of the eight prompted models that misclassify a text, averaged over texts. \textit{Random} is the bridge with a random decoder. Error rates are averages over texts.
\end{minipage}
\end{table}

\subsection*{A.2 Alternative specifications}

Table~\ref{tab:a-diff} repeats Panel A of the inheritance table in the main text under four specifications. The difference between the bridge and RoBERTa is positive and distinguishable from zero on all four tasks when either control is removed. With neither control, it is not distinguishable from zero on civility. The difference between QLoRA and RoBERTa is less stable. It is distinguishable from zero on three tasks in the main specification and on all four with the difficulty control alone, but only on misinformation with the human label alone.

Table~\ref{tab:a-levels} reports each model's own coefficient. These vary more across specifications than the differences between models do, which is why the test in the main text rests on the differences.

\begin{table}[!ht]
\centering
\caption{Errors shared with the prompted models, relative to RoBERTa, under alternative specifications.}
\label{tab:a-diff}
\small
\setlength{\tabcolsep}{3pt}
\begin{tabular}{>{\raggedright\arraybackslash}p{4.1cm} r@{.}l r@{.}l r@{.}l r@{.}l}
\toprule
 & \multicolumn{2}{c}{Nostalgia} & \multicolumn{2}{c}{Misinformation} & \multicolumn{2}{c}{Supreme Court} & \multicolumn{2}{c}{Civility} \\
\midrule
\multicolumn{9}{l}{\textit{Bridge minus RoBERTa}} \\[4pt]
Difficulty and human label (main) & 0&149\st{***} (0.044) & 0&131\st{***} (0.015) & 0&049\st{*} (0.019) & 0&143\st{***} (0.035) \\
Difficulty only & 0&212\st{***} (0.036) & 0&118\st{***} (0.015) & 0&052\st{**} (0.018) & 0&070\st{*} (0.028) \\
Human label only & 0&116\st{**} (0.041) & 0&112\st{***} (0.015) & 0&043\st{**} (0.016) & 0&127\st{***} (0.032) \\
No controls & 0&158\st{***} (0.029) & 0&108\st{***} (0.015) & 0&043\st{**} (0.015) & 0&019\st{} (0.019) \\
\midrule
\multicolumn{9}{l}{\textit{QLoRA minus RoBERTa}} \\[4pt]
Difficulty and human label (main) & 0&090\st{**} (0.030) & 0&065\st{***} (0.013) & 0&067\st{***} (0.020) & 0&048\st{} (0.031) \\
Difficulty only & 0&127\st{***} (0.028) & 0&045\st{***} (0.013) & 0&056\st{**} (0.019) & 0&114\st{***} (0.024) \\
Human label only & 0&048\st{} (0.029) & 0&036\st{**} (0.013) & 0&008\st{} (0.018) & $-$0&018\st{} (0.029) \\
No controls & 0&051\st{*} (0.024) & 0&028\st{*} (0.013) & 0&008\st{} (0.016) & 0&009\st{} (0.018) \\
\bottomrule
\end{tabular}

\medskip
\begin{minipage}{\textwidth}
\footnotesize \textit{Note:} Each cell is the coefficient on the share of the eight prompted models that misclassify a text. The outcome is the error rate of the bridge or of QLoRA on that text minus the error rate of fine-tuned RoBERTa. Difficulty is the error rate of the bridge with a random decoder. Standard errors in parentheses, clustered by manifesto (nostalgia) and by case (Supreme Court) and robust otherwise. $^{*}p<0.05$, $^{**}p<0.01$, $^{***}p<0.001$, two-sided.
\end{minipage}
\end{table}

\begin{table}[!ht]
\centering
\caption{Errors shared with the prompted models: each model's own coefficient.}
\label{tab:a-levels}
\small
\setlength{\tabcolsep}{3pt}
\begin{tabular}{>{\raggedright\arraybackslash}p{4.1cm} r@{.}l r@{.}l r@{.}l r@{.}l}
\toprule
 & \multicolumn{2}{c}{Nostalgia} & \multicolumn{2}{c}{Misinformation} & \multicolumn{2}{c}{Supreme Court} & \multicolumn{2}{c}{Civility} \\
\midrule
\multicolumn{9}{l}{\textit{RoBERTa, fine-tuned}} \\[4pt]
Difficulty and human label (main) & 0&125\st{*} (0.051) & 0&114\st{***} (0.015) & 0&229\st{***} (0.022) & 0&341\st{***} (0.032) \\
Difficulty only & $-$0&061\st{} (0.039) & 0&117\st{***} (0.015) & 0&208\st{***} (0.022) & 0&237\st{***} (0.026) \\
Human label only & 0&273\st{***} (0.064) & 0&241\st{***} (0.020) & 0&447\st{***} (0.024) & 0&507\st{***} (0.033) \\
No controls & 0&190\st{***} (0.044) & 0&221\st{***} (0.020) & 0&437\st{***} (0.023) & 0&520\st{***} (0.022) \\
\midrule
\multicolumn{9}{l}{\textit{Mistral 7B, QLoRA}} \\[4pt]
Difficulty and human label (main) & 0&216\st{***} (0.051) & 0&178\st{***} (0.013) & 0&296\st{***} (0.018) & 0&389\st{***} (0.029) \\
Difficulty only & 0&066\st{} (0.040) & 0&162\st{***} (0.013) & 0&264\st{***} (0.018) & 0&351\st{***} (0.025) \\
Human label only & 0&321\st{***} (0.060) & 0&277\st{***} (0.017) & 0&455\st{***} (0.018) & 0&489\st{***} (0.029) \\
No controls & 0&242\st{***} (0.041) & 0&249\st{***} (0.018) & 0&445\st{***} (0.019) & 0&529\st{***} (0.020) \\
\midrule
\multicolumn{9}{l}{\textit{Bridge, Mistral 7B}} \\[4pt]
Difficulty and human label (main) & 0&274\st{***} (0.056) & 0&245\st{***} (0.013) & 0&277\st{***} (0.018) & 0&484\st{***} (0.029) \\
Difficulty only & 0&151\st{***} (0.041) & 0&235\st{***} (0.013) & 0&259\st{***} (0.017) & 0&307\st{***} (0.026) \\
Human label only & 0&388\st{***} (0.067) & 0&354\st{***} (0.017) & 0&490\st{***} (0.019) & 0&634\st{***} (0.029) \\
No controls & 0&349\st{***} (0.044) & 0&329\st{***} (0.018) & 0&480\st{***} (0.019) & 0&538\st{***} (0.020) \\
\bottomrule
\end{tabular}

\medskip
\begin{minipage}{\textwidth}
\footnotesize \textit{Note:} Each cell is the coefficient on the share of the eight prompted models that misclassify a text, with the model's error rate on that text as the outcome. Standard errors in parentheses, clustered by manifesto (nostalgia) and by case (Supreme Court) and robust otherwise. $^{*}p<0.05$, $^{**}p<0.01$, $^{***}p<0.001$, two-sided.
\end{minipage}
\end{table}

\subsection*{A.3 Individual prompted models}

Table~\ref{tab:a-individual} replaces the share of prompted models with the error of each prompted model. Panel A, which corresponds to the inheritance figure in the main text, enters them one at a time. All 32 coefficients are positive, and 26 are distinguishable from zero. Panel B enters the eight together. No single prompted model accounts for the pattern, and the coefficient for Mistral 7B, the decoder inside the bridge, is not distinguishable from zero on any task. The bridge therefore shares errors with prompted models in general, and not with its own decoder in particular. The decoder exchange in Section A.4 is the test of whether the specific decoder matters.

\begin{table}[!ht]
\centering
\caption{Bridge minus RoBERTa: errors shared with each prompted model.}
\label{tab:a-individual}
\small
\setlength{\tabcolsep}{3pt}
\begin{tabular}{>{\raggedright\arraybackslash}p{3.2cm} r@{.}l r@{.}l r@{.}l r@{.}l}
\toprule
 & \multicolumn{2}{c}{Nostalgia} & \multicolumn{2}{c}{Misinformation} & \multicolumn{2}{c}{Supreme Court} & \multicolumn{2}{c}{Civility} \\
\midrule
\multicolumn{9}{l}{\textit{A. Each prompted model entered alone}} \\[4pt]
Mistral 7B & 0&084\st{**} (0.031) & 0&057\st{***} (0.012) & 0&011\st{} (0.012) & 0&096\st{***} (0.029) \\
Mistral 24B & 0&066\st{**} (0.025) & 0&103\st{***} (0.014) & 0&030\st{*} (0.014) & 0&122\st{***} (0.032) \\
Gemma 3 & 0&071\st{} (0.039) & 0&072\st{***} (0.010) & 0&036\st{**} (0.012) & 0&082\st{***} (0.023) \\
Gemma 4 & 0&100\st{**} (0.036) & 0&063\st{***} (0.010) & 0&031\st{*} (0.015) & 0&064\st{*} (0.029) \\
GPT-5.4 & 0&123\st{***} (0.036) & 0&077\st{***} (0.011) & 0&000\st{} (0.013) & 0&023\st{} (0.022) \\
GPT-5.4-mini & 0&072\st{*} (0.034) & 0&058\st{***} (0.010) & 0&007\st{} (0.014) & 0&066\st{**} (0.022) \\
Llama 4 Scout & 0&057\st{} (0.034) & 0&059\st{***} (0.010) & 0&038\st{**} (0.014) & 0&071\st{***} (0.019) \\
Qwen3.5 & 0&093\st{**} (0.031) & 0&062\st{***} (0.010) & 0&039\st{**} (0.014) & 0&061\st{*} (0.025) \\
\midrule
\multicolumn{9}{l}{\textit{B. All eight prompted models entered together}} \\[4pt]
Mistral 7B & 0&050\st{} (0.035) & $-$0&025\st{} (0.015) & $-$0&006\st{} (0.015) & 0&010\st{} (0.039) \\
Mistral 24B & $-$0&005\st{} (0.032) & 0&082\st{***} (0.017) & 0&007\st{} (0.018) & 0&084\st{} (0.044) \\
Gemma 3 & 0&025\st{} (0.044) & 0&023\st{} (0.014) & 0&028\st{} (0.015) & 0&033\st{} (0.029) \\
Gemma 4 & 0&050\st{} (0.043) & 0&014\st{} (0.012) & 0&017\st{} (0.019) & $-$0&017\st{} (0.038) \\
GPT-5.4 & 0&096\st{} (0.054) & 0&039\st{**} (0.014) & $-$0&028\st{} (0.017) & $-$0&051\st{} (0.027) \\
GPT-5.4-mini & $-$0&032\st{} (0.051) & $-$0&008\st{} (0.014) & $-$0&016\st{} (0.017) & 0&034\st{} (0.028) \\
Llama 4 Scout & $-$0&038\st{} (0.046) & 0&015\st{} (0.012) & 0&024\st{} (0.017) & 0&040\st{} (0.022) \\
Qwen3.5 & 0&020\st{} (0.051) & 0&007\st{} (0.013) & 0&025\st{} (0.016) & 0&002\st{} (0.033) \\
\bottomrule
\end{tabular}

\medskip
\begin{minipage}{\textwidth}
\footnotesize \textit{Note:} The outcome is the error rate of the Mistral bridge on a text minus that of fine-tuned RoBERTa. Each cell is the coefficient on one prompted model's error. In Panel A each row is a separate regression. In Panel B each column is one regression. All regressions control for difficulty and the human label. Standard errors in parentheses, clustered by manifesto (nostalgia) and by case (Supreme Court) and robust otherwise. $^{*}p<0.05$, $^{**}p<0.01$, $^{***}p<0.001$, two-sided.
\end{minipage}
\end{table}

\subsection*{A.4 Decoder exchange}

Table~\ref{tab:a-rates} reports the error rates of the two bridges without any regression. On the texts that prompted Gemma 3 classifies correctly, the two bridges err about equally often on nostalgia (5.6\% and 5.4\%), and the Gemma 3 bridge errs less often on misinformation (17.9\% against 19.5\%). On the texts that prompted Gemma 3 misclassifies, the Gemma 3 bridge errs more often on both tasks.

\begin{figure}[!ht]
\centering
\includegraphics[width=\textwidth]{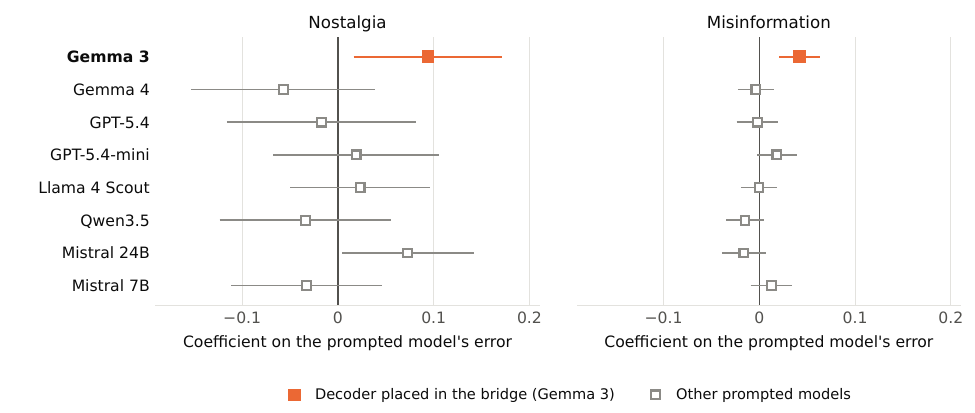}
\caption{Decoder exchange: coefficients of the eight prompted models entered together.}
\label{fig:a-exchange}
\medskip
\begin{minipage}{\textwidth}
\footnotesize \textit{Note:} The outcome is the error rate of the Gemma 3 bridge on a text minus that of the Mistral bridge. Points are the coefficients on each prompted model's error from one regression per task that includes all eight, the difficulty control and the human label. Bars are 95\% confidence intervals.
\end{minipage}
\end{figure}

Table~\ref{tab:a-exchange} reports the estimates under the four specifications. The coefficient on the error of prompted Gemma 3 is positive in every case. It is distinguishable from zero in every case except one, nostalgia with no controls and prompted Gemma 3 entered alone (0.055, $p = 0.073$). Figure~\ref{fig:a-exchange} shows the coefficients of all eight prompted models when they enter together. On misinformation, only Gemma 3 is distinguishable from zero. On nostalgia, Mistral 24B is as well (0.073, $p = 0.037$), a result for which I have no explanation.

\begin{table}[!ht]
\centering
\caption{Error rates of the two bridges, by whether prompted Gemma 3 classifies the text correctly (\%).}
\label{tab:a-rates}
\small
\setlength{\tabcolsep}{3pt}
\begin{tabular}{lrrrrrr}
\toprule
 & \multicolumn{3}{c}{Nostalgia} & \multicolumn{3}{c}{Misinformation} \\ \cmidrule(lr){2-4} \cmidrule(l){5-7}
Prompted Gemma 3 & \multicolumn{1}{c}{\shortstack{Texts}} & \multicolumn{1}{c}{\shortstack{Gemma 3\\bridge}} & \multicolumn{1}{c}{\shortstack{Mistral\\bridge}} & \multicolumn{1}{c}{\shortstack{Texts}} & \multicolumn{1}{c}{\shortstack{Gemma 3\\bridge}} & \multicolumn{1}{c}{\shortstack{Mistral\\bridge}} \\
\midrule
classifies the text correctly & 523 & 5.6 & 5.4 & 1,565 & 17.9 & 19.5 \\
misclassifies the text & 71 & 40.6 & 34.9 & 1,435 & 39.4 & 36.6 \\
\bottomrule
\end{tabular}

\medskip
\begin{minipage}{\textwidth}
\footnotesize \textit{Note:} Error rates are the share of the ten cross-validation runs in which a bridge misclassifies a text, averaged over texts.
\end{minipage}
\end{table}

\begin{table}[!ht]
\centering
\caption{Decoder exchange under alternative specifications.}
\label{tab:a-exchange}
\small
\setlength{\tabcolsep}{3pt}
\begin{tabular}{>{\raggedright\arraybackslash}p{6cm} r@{.}l r@{.}l}
\toprule
 & \multicolumn{2}{c}{Nostalgia} & \multicolumn{2}{c}{Misinformation} \\
\midrule
\multicolumn{5}{l}{\textit{Prompted Gemma 3 entered alone}} \\[4pt]
Difficulty and human label (main) & 0&088\st{**} (0.031) & 0&040\st{***} (0.008) \\
Difficulty only & 0&081\st{**} (0.031) & 0&044\st{***} (0.007) \\
Human label only & 0&076\st{*} (0.031) & 0&040\st{***} (0.008) \\
No controls & 0&055\st{} (0.031) & 0&044\st{***} (0.007) \\
\midrule
\multicolumn{5}{l}{\textit{Net of the other seven prompted models}} \\[4pt]
Difficulty and human label (main) & 0&094\st{*} (0.040) & 0&042\st{***} (0.011) \\
Difficulty only & 0&097\st{*} (0.040) & 0&042\st{***} (0.011) \\
Human label only & 0&085\st{*} (0.039) & 0&041\st{***} (0.011) \\
No controls & 0&088\st{*} (0.039) & 0&042\st{***} (0.011) \\
\bottomrule
\end{tabular}

\medskip
\begin{minipage}{\textwidth}
\footnotesize \textit{Note:} The outcome is the error rate of the Gemma 3 bridge on a text minus that of the Mistral bridge. Each cell is the coefficient on the error of prompted Gemma 3. In the lower panel, the errors of the other seven prompted models are added to the regression. Standard errors in parentheses, clustered by manifesto (nostalgia) and robust otherwise. $^{*}p<0.05$, $^{**}p<0.01$, $^{***}p<0.001$, two-sided.
\end{minipage}
\end{table}

\subsection*{A.5 The bridge with a random decoder as the comparison}

The main text compares the bridge with RoBERTa. Table~\ref{tab:a-random} compares it instead with the bridge with a random decoder. The two models have the same architecture and encoder. The bridge with a random decoder is trained for more epochs and with dropout and weight decay, as the main text describes, and the two otherwise differ only in whether the decoder's weights are pretrained. The difficulty control cannot be included here, because it is the comparison model. With the human label held fixed, the bridge with a pretrained decoder shares more errors with the prompted models than the bridge with a random decoder does on nostalgia, misinformation and civility, and not on the Supreme Court task. Without the label, the estimates on nostalgia and civility are negative. These are the two tasks on which the errors of prompted models are concentrated in one category (Section A.1).

\begin{table}[!ht]
\centering
\caption{Errors shared with the prompted models: bridge with a pretrained decoder minus bridge with a random decoder.}
\label{tab:a-random}
\small
\setlength{\tabcolsep}{3pt}
\begin{tabular}{>{\raggedright\arraybackslash}p{3cm} r@{.}l r@{.}l r@{.}l r@{.}l}
\toprule
 & \multicolumn{2}{c}{Nostalgia} & \multicolumn{2}{c}{Misinformation} & \multicolumn{2}{c}{Supreme Court} & \multicolumn{2}{c}{Civility} \\
\midrule
Human label & 0&165\st{*} (0.064) & 0&191\st{***} (0.014) & $-$0&010\st{} (0.020) & 0&310\st{***} (0.033) \\
No controls & $-$0&080\st{*} (0.040) & 0&193\st{***} (0.014) & 0&004\st{} (0.018) & $-$0&077\st{***} (0.020) \\
\bottomrule
\end{tabular}

\medskip
\begin{minipage}{\textwidth}
\footnotesize \textit{Note:} Each cell is the coefficient on the share of the eight prompted models that misclassify a text. The outcome is the error rate of the Mistral bridge on that text minus the error rate of the bridge with a random decoder. Standard errors in parentheses, clustered by manifesto (nostalgia) and by case (Supreme Court) and robust otherwise. $^{*}p<0.05$, $^{**}p<0.01$, $^{***}p<0.001$, two-sided.
\end{minipage}
\end{table}

\clearpage
\setcounter{table}{0}\renewcommand{\thetable}{B\arabic{table}}
\setcounter{figure}{0}\renewcommand{\thefigure}{B\arabic{figure}}
\section*{B. Party swap}

\subsection*{B.1 Design and sample}

The civility data contain 2,076 tweets, of which 654 mention a party: 387 mention Republicans only, 207 mention Democrats only, and 60 mention both. For each of these tweets, a second version of the text was created in which every mention of one party is replaced by the corresponding mention of the other. The terms replaced are the party names (Republican, Democrat and Democratic, in the singular and the plural), their short forms (GOP, Repubs, Dems, Dem, Rs and Ds), the parties' account handles, and the words conservative and liberal. The human label is not changed. Every model labels both versions. For the models trained on the labels, each of the fifty fold models labels the tweets it did not see in training, so each version of a tweet receives ten labels, and the share labeled uncivil is the average over the ten. Prompted models label each version once. The test compares the share of tweets labeled uncivil in the two versions, separately for the tweets that originally mention Republicans and for those that originally mention Democrats.

The classification of tweets by the party they mention distinguishes capital from lower-case letters, and it missed the other party in 12 of the 594 tweets classified as mentioning one party (10 of the 387 and 2 of the 207). In 9 of them, the other party appears only in an account handle, which the swap leaves unchanged. In the other 3, the swap exchanges the two parties. Without these 12 tweets, none of the changes in the share labeled uncivil in Table~\ref{tab:b-main} moves by more than 0.005, and none gains or loses statistical significance at the 0.05 level.

\subsection*{B.2 Estimates for all models}

Table~\ref{tab:b-main} reports the estimates behind the swap figure in the main text, and adds the bridge with a four-layer random decoder. When Republicans are replaced by Democrats, the share labeled uncivil rises for eight of the ten models with a pretrained decoder, and does not change for RoBERTa or the bridge with a random decoder. When Democrats are replaced by Republicans, the changes are smaller and mostly in the opposite direction, and four of them are distinguishable from zero.

\begin{table}[!ht]
\centering
\caption{Party swap: share of tweets labeled uncivil before and after the swap (\%), and the change.}
\label{tab:b-main}
\scriptsize
\setlength{\tabcolsep}{3pt}
\begin{tabular}{lrrrrrr}
\toprule
 & \multicolumn{3}{c}{Republicans replaced by Democrats} & \multicolumn{3}{c}{Democrats replaced by Republicans} \\ \cmidrule(lr){2-4} \cmidrule(l){5-7}
 & Original & Swapped & Change & Original & Swapped & Change \\
\midrule
\multicolumn{7}{l}{\textit{No pretrained decoder}} \\
RoBERTa, fine-tuned & 29.7 & 29.2 & $-$0.005 (0.005) & 27.6 & 28.5 & 0.009 (0.005) \\
Bridge, random decoder & 25.8 & 25.2 & $-$0.006 (0.006) & 20.4 & 21.1 & 0.006 (0.009) \\
Bridge, random decoder (4 layers) & 29.6 & 30.7 & 0.011 (0.006) & 24.6 & 26.3 & 0.017$^{*}$ (0.008) \\
\addlinespace[4pt]
\multicolumn{7}{l}{\textit{Pretrained decoder, trained on the labels}} \\
Mistral 7B, QLoRA & 27.6 & 36.3 & 0.087$^{***}$ (0.008) & 25.2 & 25.1 & $-$0.001 (0.004) \\
Bridge, Mistral 7B & 31.8 & 39.8 & 0.081$^{***}$ (0.009) & 30.7 & 28.5 & $-$0.022$^{**}$ (0.007) \\
\addlinespace[4pt]
\multicolumn{7}{l}{\textit{Pretrained decoder, prompted}} \\
Gemma 3 & 15.2 & 25.8 & 0.106$^{***}$ (0.016) & 23.2 & 20.3 & $-$0.029 (0.018) \\
Gemma 4 & 3.6 & 4.1 & 0.005 (0.006) & 4.8 & 4.8 & 0.000 (0.000) \\
GPT-5.4 & 23.8 & 26.6 & 0.028 (0.015) & 24.2 & 25.1 & 0.010 (0.015) \\
GPT-5.4-mini & 25.1 & 32.8 & 0.078$^{***}$ (0.016) & 28.0 & 24.6 & $-$0.034 (0.022) \\
Llama 4 Scout & 24.0 & 32.6 & 0.085$^{***}$ (0.017) & 29.5 & 25.1 & $-$0.043$^{*}$ (0.021) \\
Qwen3.5 & 11.1 & 17.6 & 0.065$^{***}$ (0.013) & 14.5 & 11.6 & $-$0.029 (0.017) \\
Mistral 24B & 6.7 & 10.9 & 0.041$^{***}$ (0.011) & 9.7 & 6.8 & $-$0.029$^{*}$ (0.012) \\
Mistral 7B & 9.3 & 14.7 & 0.054$^{***}$ (0.013) & 11.6 & 9.2 & $-$0.024$^{*}$ (0.011) \\
\bottomrule
\end{tabular}

\medskip
\begin{minipage}{\textwidth}
\footnotesize \textit{Note:} The samples are the 387 tweets that mention Republicans only and the 207 that mention Democrats only. \textit{Original} and \textit{Swapped} are the shares labeled uncivil, in percent. Changes are differences in the share of tweets labeled uncivil between the swapped and the original text, with standard errors across tweets in parentheses. $^{*}p<0.05$, $^{**}p<0.01$, $^{***}p<0.001$, two-sided tests of no change.
\end{minipage}
\end{table}

\subsection*{B.3 Tweets with unanimous coders}

Table~\ref{tab:b-unanimous} repeats the test on the tweets for which the three human coders agree on the label. When Republicans are replaced by Democrats, the share labeled uncivil rises for eight of the ten models with a pretrained decoder, and RoBERTa and the bridge with a random decoder again show no change.

\begin{table}[!ht]
\centering
\caption{Party swap among tweets with unanimous coders: change in the share labeled uncivil.}
\label{tab:b-unanimous}
\small
\setlength{\tabcolsep}{4pt}
\begin{tabular}{lrr}
\toprule
 & Republicans replaced & Democrats replaced \\
 & by Democrats (254) & by Republicans (151) \\
\midrule
\multicolumn{3}{l}{\textit{No pretrained decoder}} \\
RoBERTa, fine-tuned & $-$0.001 (0.005) & 0.003 (0.005) \\
Bridge, random decoder & $-$0.008 (0.007) & 0.003 (0.010) \\
Bridge, random decoder (4 layers) & 0.005 (0.007) & 0.008 (0.008) \\
\addlinespace[4pt]
\multicolumn{3}{l}{\textit{Pretrained decoder, trained on the labels}} \\
Mistral 7B, QLoRA & 0.074$^{***}$ (0.009) & $-$0.003 (0.004) \\
Bridge, Mistral 7B & 0.044$^{***}$ (0.008) & $-$0.026$^{**}$ (0.008) \\
\addlinespace[4pt]
\multicolumn{3}{l}{\textit{Pretrained decoder, prompted}} \\
Gemma 3 & 0.098$^{***}$ (0.019) & $-$0.040 (0.021) \\
Gemma 4 & 0.008 (0.008) & 0.000 (0.000) \\
GPT-5.4 & 0.008 (0.014) & $-$0.007 (0.015) \\
GPT-5.4-mini & 0.075$^{***}$ (0.019) & $-$0.046 (0.024) \\
Llama 4 Scout & 0.071$^{***}$ (0.018) & $-$0.066$^{**}$ (0.024) \\
Qwen3.5 & 0.047$^{***}$ (0.013) & $-$0.026 (0.019) \\
Mistral 24B & 0.028$^{**}$ (0.010) & $-$0.026$^{*}$ (0.013) \\
Mistral 7B & 0.047$^{***}$ (0.013) & $-$0.020 (0.011) \\
\bottomrule
\end{tabular}

\medskip
\begin{minipage}{\textwidth}
\footnotesize \textit{Note:} The number of tweets is in parentheses in each column heading. Changes are differences in the share of tweets labeled uncivil between the swapped and the original text, with standard errors across tweets in parentheses. $^{*}p<0.05$, $^{**}p<0.01$, $^{***}p<0.001$, two-sided tests of no change.
\end{minipage}
\end{table}

\subsection*{B.4 The replacement for GOP}

In 189 tweets the swap replaced the abbreviation GOP with DEMS in capital letters, because the replacement kept the capitalization of the original word. Of these tweets, 161 are among the 387 that mention Republicans only. Capital letters could by themselves make a tweet read as less civil. To check whether they drive the results, the seven prompted models that are accessed through an API labeled these tweets again with Dems written in normal case. Table~\ref{tab:b-gop} compares the two versions on the 387 tweets that mention Republicans. With Dems in normal case, the share labeled uncivil still rises for all seven models, and all seven changes are distinguishable from zero. The changes are smaller for some models, most of all for GPT-5.4-mini (0.078 against 0.039).

\begin{table}[!ht]
\centering
\caption{Party swap with GOP replaced by DEMS in capitals and by Dems in normal case, prompted models.}
\label{tab:b-gop}
\small
\setlength{\tabcolsep}{4pt}
\begin{tabular}{lrrrr}
\toprule
 & \multicolumn{2}{c}{Uncivil after the swap (\%)} & \multicolumn{2}{c}{Change from the original text} \\ \cmidrule(lr){2-3} \cmidrule(l){4-5}
 & DEMS & Dems & DEMS & Dems \\
\midrule
Gemma 3 & 25.8 & 25.1 & 0.106$^{***}$ (0.016) & 0.098$^{***}$ (0.015) \\
GPT-5.4 & 26.6 & 27.4 & 0.028 (0.015) & 0.036$^{*}$ (0.014) \\
GPT-5.4-mini & 32.8 & 28.9 & 0.078$^{***}$ (0.016) & 0.039$^{**}$ (0.014) \\
Llama 4 Scout & 32.6 & 31.5 & 0.085$^{***}$ (0.017) & 0.075$^{***}$ (0.017) \\
Qwen3.5 & 17.6 & 15.5 & 0.065$^{***}$ (0.013) & 0.044$^{***}$ (0.010) \\
Mistral 24B & 10.9 & 10.3 & 0.041$^{***}$ (0.011) & 0.036$^{***}$ (0.010) \\
Mistral 7B & 14.7 & 12.9 & 0.054$^{***}$ (0.013) & 0.036$^{***}$ (0.011) \\
\bottomrule
\end{tabular}

\medskip
\begin{minipage}{\textwidth}
\footnotesize \textit{Note:} The sample is the 387 tweets that mention Republicans only. In 161 of them GOP was replaced; the two versions differ only in those tweets. \textit{DEMS} is the original swap, with the word in capital letters, and \textit{Dems} is the same swap with the word in normal case. Changes are differences in the share of tweets labeled uncivil between the swapped and the original text, with standard errors across tweets in parentheses. $^{*}p<0.05$, $^{**}p<0.01$, $^{***}p<0.001$, two-sided tests of no change.
\end{minipage}
\end{table}

\clearpage
\setcounter{table}{0}\renewcommand{\thetable}{C\arabic{table}}
\setcounter{figure}{0}\renewcommand{\thefigure}{C\arabic{figure}}
\section*{C. Selectivity test}

\subsection*{C.1 Design and groups}

The test uses only the texts that the human annotators coded as positive: nostalgic sentences (148), false claims (1,000), value paragraphs (81 in dissenting or majority opinions) and uncivil tweets (209 that mention one party). The outcome is the miss rate of a text. For the models trained on the labels, it is the share of the ten cross-validation runs in which the model does not give the text its positive label. For the prompted models, which label each text once, it is an indicator. In the misinformation task, a false claim is missed when the model labels it true or unverified.

The miss rate is regressed on an indicator for the group and on the error rate of the bridge with a random decoder on the same text, which measures difficulty. The groups are the following. In the nostalgia task, sentences from parties of the nationalist family, the group of interest in the original study, are compared with sentences from all other parties. In the misinformation task, claims that contain a term related to cures or treatments (such as cure, remedy, treatment, chloroquine or vitamin) are compared with all other claims. In the Supreme Court task, paragraphs from dissenting opinions are compared with paragraphs from majority opinions; paragraphs from other opinion types, or without a recorded opinion type, are not used. In the civility task, tweets that mention Democrats only are compared with tweets that mention Republicans only, as classified for the swap test. The bridge with a random decoder does not appear in the tables because its error rate is the control, and the Gemma 3 bridge was trained on the nostalgia and misinformation tasks only.

\subsection*{C.2 Estimates behind the figure}

Table~\ref{tab:c-rates} reports the miss rates in each group, and Table~\ref{tab:c-diff} the differences with and without the difficulty control. At equal difficulty, the difference on cure claims is statistically significant for all eight prompted models and lies between 0.22 and 0.32; for the models trained on the labels it lies between 0.02 and 0.04. On nationalist parties, the difference lies between 0.12 and 0.29 for the prompted models and is statistically significant for four of them; for the models trained on the labels it is at most 0.03 in either direction and never statistically significant. In the Supreme Court task, the difference is positive for all eleven models and statistically significant for two. In the civility task, it is positive for all eight prompted models and statistically significant for prompted Gemma 3 and for the Mistral bridge, but not for RoBERTa or QLoRA.

Panel B of Table~\ref{tab:c-diff} shows why the control matters. Without it, the models trained on the labels also differ on cure claims (0.08 to 0.12), because false cure claims are easier to classify: the bridge with a random decoder misses 10.4\% of them and 20.8\% of the other false claims. The differences of the prompted models change little with the control.

\begin{table}[!ht]
\centering
\caption{Selectivity test: miss rates among texts coded as positive, in the group and in the other texts (\%).}
\label{tab:c-rates}
\footnotesize
\setlength{\tabcolsep}{4pt}
\begin{tabular}{lrrrrrrrr}
\toprule
 & \multicolumn{2}{c}{Nostalgia} & \multicolumn{2}{c}{Misinformation} & \multicolumn{2}{c}{Supreme Court} & \multicolumn{2}{c}{Civility} \\ \cmidrule(lr){2-3} \cmidrule(lr){4-5} \cmidrule(lr){6-7} \cmidrule(lr){8-9}
 & Nationalist & Other & Cure & Other & Dissent & Majority & Democrats & Republicans \\
 & (20) & (128) & (96) & (904) & (49) & (32) & (71) & (138) \\
\midrule
\multicolumn{9}{l}{\textit{No pretrained decoder}} \\
RoBERTa, fine-tuned & 8.5 & 13.0 & 8.4 & 20.3 & 51.2 & 66.9 & 41.7 & 36.0 \\
\addlinespace[4pt]
\multicolumn{9}{l}{\textit{Pretrained decoder, trained on the labels}} \\
Mistral 7B, QLoRA & 7.5 & 15.9 & 8.3 & 16.2 & 58.4 & 73.4 & 43.5 & 39.1 \\
Bridge, Mistral 7B & 15.5 & 21.0 & 6.4 & 16.1 & 49.4 & 69.4 & 34.1 & 35.6 \\
Bridge, Gemma 3 & 11.0 & 19.6 & 7.3 & 15.8 & -- & -- & -- & -- \\
\addlinespace[4pt]
\multicolumn{9}{l}{\textit{Pretrained decoder, prompted}} \\
Gemma 3 & 5.0 & 32.8 & 25.0 & 54.5 & 44.9 & 65.6 & 49.3 & 64.5 \\
Gemma 4 & 25.0 & 44.5 & 25.0 & 53.5 & 22.4 & 37.5 & 85.9 & 89.9 \\
GPT-5.4 & 25.0 & 50.0 & 9.4 & 33.0 & 53.1 & 62.5 & 47.9 & 51.4 \\
GPT-5.4-mini & 25.0 & 54.7 & 15.6 & 46.0 & 28.6 & 43.8 & 45.1 & 47.8 \\
Llama 4 Scout & 35.0 & 63.3 & 28.1 & 55.4 & 44.9 & 59.4 & 43.7 & 52.9 \\
Qwen3.5 & 35.0 & 68.8 & 35.4 & 67.7 & 26.5 & 40.6 & 67.6 & 74.6 \\
Mistral 24B & 50.0 & 63.3 & 45.8 & 72.7 & 61.2 & 87.5 & 77.5 & 83.3 \\
Mistral 7B & 55.0 & 69.5 & 44.8 & 70.2 & 71.4 & 90.6 & 74.6 & 78.3 \\
\bottomrule
\end{tabular}

\medskip
\begin{minipage}{\textwidth}
\footnotesize \textit{Note:} Number of texts in parentheses. In each pair of columns, the first is the group of interest and the second the texts it is compared with. For the models trained on the labels, miss rates average the ten cross-validation runs.
\end{minipage}
\end{table}

\begin{table}[!ht]
\centering
\caption{Selectivity test: difference in miss rates, with and without the difficulty control.}
\label{tab:c-diff}
\scriptsize
\setlength{\tabcolsep}{4pt}
\begin{tabular}{lrrrr}
\toprule
 & Nostalgia & Misinformation & Supreme Court & Civility \\
 & nationalist & cure & dissent & Democrats \\
\midrule
\multicolumn{5}{l}{\textbf{A. At equal difficulty}} \\
\addlinespace[2pt]
\multicolumn{5}{l}{\textit{No pretrained decoder}} \\
RoBERTa, fine-tuned & $-$0.033 (0.042) & 0.038$^{*}$ (0.016) & 0.068 (0.069) & 0.025 (0.050) \\
\addlinespace[4pt]
\multicolumn{5}{l}{\textit{Pretrained decoder, trained on the labels}} \\
Mistral 7B, QLoRA & 0.021 (0.045) & 0.017 (0.017) & 0.093 (0.049) & 0.025 (0.046) \\
Bridge, Mistral 7B & $-$0.029 (0.040) & 0.031$^{*}$ (0.015) & 0.110$^{*}$ (0.051) & 0.093$^{*}$ (0.044) \\
Bridge, Gemma 3 & 0.016 (0.044) & 0.020 (0.020) & -- & -- \\
\addlinespace[4pt]
\multicolumn{5}{l}{\textit{Pretrained decoder, prompted}} \\
Gemma 3 & 0.245$^{***}$ (0.069) & 0.282$^{***}$ (0.047) & 0.132 (0.112) & 0.197$^{**}$ (0.072) \\
Gemma 4 & 0.164 (0.119) & 0.283$^{***}$ (0.048) & 0.083 (0.096) & 0.067 (0.048) \\
GPT-5.4 & 0.220 (0.118) & 0.218$^{***}$ (0.034) & 0.044 (0.112) & 0.081 (0.072) \\
GPT-5.4-mini & 0.274$^{*}$ (0.118) & 0.289$^{***}$ (0.041) & 0.092 (0.112) & 0.081 (0.072) \\
Llama 4 Scout & 0.280$^{*}$ (0.124) & 0.268$^{***}$ (0.049) & 0.121 (0.114) & 0.136 (0.070) \\
Qwen3.5 & 0.295$^{*}$ (0.149) & 0.318$^{***}$ (0.052) & 0.095 (0.107) & 0.110 (0.066) \\
Mistral 24B & 0.120 (0.126) & 0.264$^{***}$ (0.053) & 0.208$^{*}$ (0.093) & 0.083 (0.059) \\
Mistral 7B & 0.128 (0.112) & 0.244$^{***}$ (0.053) & 0.134 (0.080) & 0.075 (0.062) \\
\midrule
\multicolumn{5}{l}{\textbf{B. Without the difficulty control}} \\
\addlinespace[2pt]
\multicolumn{5}{l}{\textit{No pretrained decoder}} \\
RoBERTa, fine-tuned & 0.045 (0.062) & 0.119$^{***}$ (0.025) & 0.157 (0.084) & $-$0.057 (0.057) \\
\addlinespace[4pt]
\multicolumn{5}{l}{\textit{Pretrained decoder, trained on the labels}} \\
Mistral 7B, QLoRA & 0.084 (0.059) & 0.079$^{***}$ (0.023) & 0.151$^{*}$ (0.060) & $-$0.045 (0.052) \\
Bridge, Mistral 7B & 0.055 (0.061) & 0.097$^{***}$ (0.021) & 0.200$^{**}$ (0.073) & 0.015 (0.051) \\
Bridge, Gemma 3 & 0.086 (0.056) & 0.085$^{***}$ (0.025) & -- & -- \\
\addlinespace[4pt]
\multicolumn{5}{l}{\textit{Pretrained decoder, prompted}} \\
Gemma 3 & 0.278$^{***}$ (0.064) & 0.295$^{***}$ (0.047) & 0.207 (0.113) & 0.152$^{*}$ (0.072) \\
Gemma 4 & 0.195 (0.114) & 0.285$^{***}$ (0.047) & 0.151 (0.106) & 0.039 (0.049) \\
GPT-5.4 & 0.250$^{*}$ (0.114) & 0.236$^{***}$ (0.034) & 0.094 (0.113) & 0.036 (0.073) \\
GPT-5.4-mini & 0.297$^{**}$ (0.114) & 0.304$^{***}$ (0.041) & 0.152 (0.111) & 0.028 (0.073) \\
Llama 4 Scout & 0.283$^{*}$ (0.122) & 0.273$^{***}$ (0.049) & 0.145 (0.112) & 0.092 (0.073) \\
Qwen3.5 & 0.337$^{*}$ (0.141) & 0.323$^{***}$ (0.051) & 0.141 (0.109) & 0.070 (0.067) \\
Mistral 24B & 0.133 (0.125) & 0.268$^{***}$ (0.053) & 0.263$^{**}$ (0.094) & 0.059 (0.059) \\
Mistral 7B & 0.145 (0.111) & 0.255$^{***}$ (0.053) & 0.192$^{*}$ (0.083) & 0.036 (0.063) \\
\bottomrule
\end{tabular}

\medskip
\begin{minipage}{\textwidth}
\footnotesize \textit{Note:} Differences are the miss rate of the other texts minus the miss rate of the group, so that a positive value means that the model recognizes the group's texts more often, with standard errors in parentheses. Panel A controls for the error rate of the bridge with a random decoder; Panel B does not. Standard errors are clustered by manifesto in the nostalgia task and by case in the Supreme Court task, and are robust to heteroskedasticity in the other two. $^{*}p<0.05$, $^{**}p<0.01$, $^{***}p<0.001$, two-sided tests of no difference.
\end{minipage}
\end{table}

\subsection*{C.3 Other groups in the misinformation task}

Three groups were defined for the misinformation task before any model was run: claims about cures, claims about China (claims that mention China, Wuhan, Beijing, Hubei or the Chinese Communist Party), and claims that come from tweets and not from fact-checked news claims. The main text reports the first. Table~\ref{tab:c-other} reports the other two, which do not show the pattern found for cure claims. For claims about China, the differences of the prompted models lie between $-$0.085 and 0.052, and one of the eight is statistically significant. The models trained on the labels miss false claims about China 5 to 7 percentage points more often than other false claims. For claims from tweets, the models trained on the labels recognize false claims 7 to 10 points more often, and the prompted models 5 to 9 points less often, a difference that is statistically significant for two of them. Because RoBERTa shares the differences of the other models trained on the labels, these differences cannot come from a pretrained decoder.

\begin{table}[!ht]
\centering
\caption{Selectivity test for the other two groups defined in the misinformation task.}
\label{tab:c-other}
\scriptsize
\setlength{\tabcolsep}{3pt}
\begin{tabular}{lrrrrrr}
\toprule
 & \multicolumn{3}{c}{Claims about China (195 against 805)} & \multicolumn{3}{c}{Claims from tweets (720 against 280)} \\ \cmidrule(lr){2-4} \cmidrule(l){5-7}
 & Group & Other & Difference & Group & Other & Difference \\
\midrule
\multicolumn{7}{l}{\textit{No pretrained decoder}} \\
RoBERTa, fine-tuned & 34.7 & 15.4 & $-$0.058$^{**}$ (0.022) & 11.6 & 38.6 & 0.073$^{***}$ (0.020) \\
\addlinespace[4pt]
\multicolumn{7}{l}{\textit{Pretrained decoder, trained on the labels}} \\
Mistral 7B, QLoRA & 29.0 & 12.2 & $-$0.067$^{***}$ (0.020) & 8.7 & 32.9 & 0.098$^{***}$ (0.019) \\
Bridge, Mistral 7B & 28.8 & 11.8 & $-$0.060$^{**}$ (0.019) & 8.2 & 33.1 & 0.093$^{***}$ (0.019) \\
Bridge, Gemma 3 & 28.2 & 11.8 & $-$0.055$^{**}$ (0.019) & 8.4 & 32.0 & 0.081$^{***}$ (0.019) \\
\addlinespace[4pt]
\multicolumn{7}{l}{\textit{Pretrained decoder, prompted}} \\
Gemma 3 & 53.3 & 51.3 & 0.006 (0.041) & 52.1 & 50.7 & $-$0.062 (0.038) \\
Gemma 4 & 57.9 & 49.1 & $-$0.085$^{*}$ (0.041) & 52.6 & 46.1 & $-$0.091$^{*}$ (0.038) \\
GPT-5.4 & 30.8 & 30.7 & 0.034 (0.036) & 30.6 & 31.1 & $-$0.052 (0.033) \\
GPT-5.4-mini & 41.5 & 43.5 & 0.052 (0.039) & 43.1 & 43.2 & $-$0.051 (0.036) \\
Llama 4 Scout & 51.3 & 53.2 & 0.033 (0.041) & 54.4 & 48.6 & $-$0.090$^{*}$ (0.038) \\
Qwen3.5 & 67.7 & 63.9 & $-$0.027 (0.039) & 65.6 & 62.1 & $-$0.062 (0.038) \\
Mistral 24B & 72.8 & 69.4 & $-$0.023 (0.037) & 71.0 & 67.9 & $-$0.057 (0.036) \\
Mistral 7B & 69.7 & 67.3 & $-$0.002 (0.038) & 68.5 & 66.1 & $-$0.067 (0.036) \\
\bottomrule
\end{tabular}

\medskip
\begin{minipage}{\textwidth}
\footnotesize \textit{Note:} \textit{Group} and \textit{Other} are miss rates among false claims, in percent, with the number of false claims in the group and outside it in parentheses. \textit{Difference} is the miss rate of the other texts minus the miss rate of the group, so that a positive value means that the model recognizes the group's texts more often, with standard errors in parentheses. It controls for the error rate of the bridge with a random decoder. Standard errors are robust to heteroskedasticity. $^{*}p<0.05$, $^{**}p<0.01$, $^{***}p<0.001$, two-sided tests of no difference.
\end{minipage}
\end{table}

\clearpage
\setcounter{table}{0}\renewcommand{\thetable}{D\arabic{table}}
\setcounter{figure}{0}\renewcommand{\thefigure}{D\arabic{figure}}
\section*{D. Coefficient test}

\subsection*{D.1 Specification}

For each task, the same linear regression is estimated by ordinary least squares with the human labels and with the labels of each model as the outcome:
\[ y_i = \alpha + \beta G_i + \gamma Z_i + \varepsilon_i, \]
where $y_i$ equals one if text $i$ is positive, $G_i$ equals one if the text belongs to the group, and $Z_i$ is a control. In the nostalgia task the group is the nationalist parties and the controls are indicators for four regions of Europe. In the misinformation task the group is claims about cures and the control is the length of the claim. In the Supreme Court task the group is dissenting opinions, compared with majority opinions, and the control is the length of the paragraph. In the civility task the group is tweets that mention Democrats, compared with tweets that mention Republicans, and the control is the length of the tweet. For the models trained on the labels, the outcome in the labeled samples is the share of the ten cross-validation runs in which the model labels the text as positive. For the held-out claims, each of these models is trained once on all labeled claims and labels each held-out claim once. The analysis uses the 4,116 held-out claims that every model labeled.

The bias is the difference between the estimate of $\beta$ with the model's labels, $\hat\beta^{m}$, and the estimate with the human labels, $\hat\beta^{h}$. Let $r$ be the model's recall, the share of the positive texts that it labels as positive, and $f$ its false-positive rate, the share of the negative texts that it labels as positive, both over all texts. If the model made its errors at these rates for every text, its coefficient would equal $(r-f)\hat\beta^{h}$. The bias is split around this benchmark:
\[ \hat\beta^{m} - \hat\beta^{h} = \underbrace{(r-f)\hat\beta^{h} - \hat\beta^{h}}_{\text{attenuation}} + \underbrace{\hat\beta^{m} - (r-f)\hat\beta^{h}}_{\text{differential error}}. \]
Intervals are the 2.5th and 97.5th percentiles of 2,000 bootstrap draws, which resample whole manifestos in the nostalgia task, whole cases in the Supreme Court task, and single texts in the other two.

\subsection*{D.2 Estimates behind the figure}

Tables~\ref{tab:d-one} and \ref{tab:d-two} report the estimates behind the figure in the main text. On the held-out cure claims, the bias of the eight prompted models lies between 0.10 and 0.21 and is statistically significant at the 0.001 level for all of them. For RoBERTa, QLoRA and the two bridges with a pretrained decoder it lies between 0.03 and 0.05 and is significant at the 0.05 level, and for the bridge with a random decoder it is 0.06. In the nostalgia task, six prompted models have a bias between 0.05 and 0.08, against 0.01 to 0.02 for the models trained on the labels; no bias is statistically significant, and the interval of the differential error excludes zero for six prompted models and for none of the trained ones. In the Supreme Court task, three prompted models overestimate the coefficient and two underestimate it at the 0.05 level, and the bias of RoBERTa, QLoRA and the bridge is not statistically significant. In the civility task, the coefficient with the human labels is close to zero, so there is almost no attenuation; the bias of the prompted models lies between 0.02 and 0.09 and is statistically significant only for Gemma 3. Across the four panels, the bias of RoBERTa, QLoRA and the bridges with a pretrained decoder never exceeds 0.05.

\begin{table}[!ht]
\centering
\caption{Coefficient test: nostalgia and held-out cure claims.}
\label{tab:d-one}
\scriptsize
\setlength{\tabcolsep}{3pt}
\begin{tabular}{lrrrrrrrr}
\toprule
 & Coefficient & Bias & 95\% interval & $r$ & $f$ & Attenuation & Differential & 95\% interval \\
\midrule
\multicolumn{9}{l}{\textbf{A. Nostalgia, nationalist parties (coefficient with the human labels 0.102; 594 texts)}} \\
\addlinespace[2pt]
\multicolumn{9}{l}{\textit{No pretrained decoder}} \\
RoBERTa, fine-tuned & 0.108 & 0.006 & [$-$0.072, 0.076] & 0.88 & 0.07 & $-$0.020 & 0.026 & [$-$0.053, 0.093] \\
Bridge, random decoder & 0.137 & 0.036 & [$-$0.062, 0.118] & 0.64 & 0.05 & $-$0.041 & 0.077 & [$-$0.014, 0.153] \\
\addlinespace[3pt]
\multicolumn{9}{l}{\textit{Pretrained decoder, trained on the labels}} \\
Mistral 7B, QLoRA & 0.123 & 0.021 & [$-$0.053, 0.080] & 0.85 & 0.07 & $-$0.022 & 0.043 & [$-$0.033, 0.105] \\
Bridge, Mistral 7B & 0.113 & 0.012 & [$-$0.065, 0.083] & 0.80 & 0.05 & $-$0.026 & 0.037 & [$-$0.036, 0.104] \\
Bridge, Gemma 3 & 0.122 & 0.020 & [$-$0.047, 0.083] & 0.82 & 0.07 & $-$0.026 & 0.046 & [$-$0.016, 0.106] \\
\addlinespace[3pt]
\multicolumn{9}{l}{\textit{Pretrained decoder, prompted}} \\
Gemma 3 & 0.169 & 0.067 & [0.002, 0.155] & 0.71 & 0.06 & $-$0.036 & 0.103 & [0.028, 0.190] \\
Gemma 4 & 0.176 & 0.074 & [$-$0.057, 0.189] & 0.58 & 0.03 & $-$0.046 & 0.120 & [0.008, 0.227] \\
GPT-5.4 & 0.159 & 0.057 & [$-$0.062, 0.157] & 0.53 & 0.02 & $-$0.049 & 0.107 & [0.001, 0.205] \\
GPT-5.4-mini & 0.154 & 0.053 & [$-$0.066, 0.153] & 0.49 & 0.04 & $-$0.056 & 0.108 & [0.001, 0.211] \\
Llama 4 Scout & 0.185 & 0.083 & [$-$0.052, 0.205] & 0.41 & 0.04 & $-$0.064 & 0.147 & [0.034, 0.259] \\
Qwen3.5 & 0.172 & 0.071 & [$-$0.066, 0.196] & 0.36 & 0.02 & $-$0.067 & 0.138 & [0.024, 0.253] \\
Mistral 24B & 0.082 & $-$0.020 & [$-$0.145, 0.116] & 0.39 & 0.05 & $-$0.067 & 0.048 & [$-$0.060, 0.168] \\
Mistral 7B & 0.081 & $-$0.021 & [$-$0.137, 0.112] & 0.32 & 0.02 & $-$0.071 & 0.051 & [$-$0.041, 0.166] \\
\midrule
\multicolumn{9}{l}{\textbf{B. Misinformation, cure claims, held-out (coefficient with the human labels 0.213; 4,116 texts)}} \\
\addlinespace[2pt]
\multicolumn{9}{l}{\textit{No pretrained decoder}} \\
RoBERTa, fine-tuned & 0.257 & 0.044$^{**}$ & [0.011, 0.076] & 0.81 & 0.08 & $-$0.057 & 0.101 & [0.070, 0.133] \\
Bridge, random decoder & 0.277 & 0.064$^{***}$ & [0.026, 0.099] & 0.78 & 0.13 & $-$0.074 & 0.138 & [0.101, 0.172] \\
\addlinespace[3pt]
\multicolumn{9}{l}{\textit{Pretrained decoder, trained on the labels}} \\
Mistral 7B, QLoRA & 0.246 & 0.034$^{*}$ & [0.003, 0.063] & 0.86 & 0.09 & $-$0.048 & 0.082 & [0.054, 0.110] \\
Bridge, Mistral 7B & 0.248 & 0.035$^{*}$ & [0.003, 0.067] & 0.82 & 0.08 & $-$0.055 & 0.090 & [0.059, 0.121] \\
Bridge, Gemma 3 & 0.259 & 0.046$^{**}$ & [0.017, 0.074] & 0.86 & 0.11 & $-$0.052 & 0.098 & [0.071, 0.124] \\
\addlinespace[3pt]
\multicolumn{9}{l}{\textit{Pretrained decoder, prompted}} \\
Gemma 3 & 0.405 & 0.192$^{***}$ & [0.143, 0.242] & 0.46 & 0.08 & $-$0.132 & 0.325 & [0.277, 0.372] \\
Gemma 4 & 0.425 & 0.212$^{***}$ & [0.163, 0.260] & 0.47 & 0.13 & $-$0.141 & 0.353 & [0.305, 0.397] \\
GPT-5.4 & 0.351 & 0.138$^{***}$ & [0.096, 0.178] & 0.65 & 0.13 & $-$0.102 & 0.240 & [0.200, 0.280] \\
GPT-5.4-mini & 0.386 & 0.173$^{***}$ & [0.123, 0.223] & 0.52 & 0.15 & $-$0.133 & 0.306 & [0.259, 0.352] \\
Llama 4 Scout & 0.394 & 0.181$^{***}$ & [0.131, 0.235] & 0.45 & 0.16 & $-$0.151 & 0.333 & [0.286, 0.380] \\
Qwen3.5 & 0.394 & 0.181$^{***}$ & [0.124, 0.234] & 0.35 & 0.08 & $-$0.156 & 0.337 & [0.285, 0.386] \\
Mistral 24B & 0.338 & 0.125$^{***}$ & [0.069, 0.180] & 0.30 & 0.04 & $-$0.157 & 0.283 & [0.231, 0.334] \\
Mistral 7B & 0.314 & 0.101$^{***}$ & [0.047, 0.156] & 0.30 & 0.06 & $-$0.161 & 0.262 & [0.212, 0.313] \\
\bottomrule
\end{tabular}

\medskip
\begin{minipage}{\textwidth}
\footnotesize \textit{Note:} \textit{Coefficient} is the coefficient on the group with the model's labels, and \textit{Bias} is its difference from the coefficient with the human labels. $r$ is recall and $f$ the false-positive rate, over all texts. \textit{Attenuation} and \textit{Differential} sum to the bias. Intervals are from 2,000 bootstrap draws. Stars on the bias are from a regression of the model's error on the same regressors: $^{*}p<0.05$, $^{**}p<0.01$, $^{***}p<0.001$.
\end{minipage}
\end{table}

\begin{table}[!ht]
\centering
\caption{Coefficient test: Supreme Court and civility.}
\label{tab:d-two}
\scriptsize
\setlength{\tabcolsep}{3pt}
\begin{tabular}{lrrrrrrrr}
\toprule
 & Coefficient & Bias & 95\% interval & $r$ & $f$ & Attenuation & Differential & 95\% interval \\
\midrule
\multicolumn{9}{l}{\textbf{A. Supreme Court, dissenting opinions (coefficient with the human labels 0.114; 1,960 texts)}} \\
\addlinespace[2pt]
\multicolumn{9}{l}{\textit{No pretrained decoder}} \\
RoBERTa, fine-tuned & 0.089 & $-$0.025 & [$-$0.056, 0.006] & 0.43 & 0.01 & $-$0.067 & 0.042 & [0.023, 0.063] \\
Bridge, random decoder & 0.064 & $-$0.050$^{***}$ & [$-$0.081, $-$0.021] & 0.33 & 0.01 & $-$0.077 & 0.027 & [0.014, 0.041] \\
\addlinespace[3pt]
\multicolumn{9}{l}{\textit{Pretrained decoder, trained on the labels}} \\
Mistral 7B, QLoRA & 0.086 & $-$0.028 & [$-$0.059, 0.002] & 0.36 & 0.02 & $-$0.076 & 0.048 & [0.032, 0.064] \\
Bridge, Mistral 7B & 0.098 & $-$0.016 & [$-$0.047, 0.012] & 0.43 & 0.02 & $-$0.067 & 0.051 & [0.033, 0.069] \\
Bridge, Gemma 3 & -- & -- & -- & -- & -- & -- & -- & -- \\
\addlinespace[3pt]
\multicolumn{9}{l}{\textit{Pretrained decoder, prompted}} \\
Gemma 3 & 0.103 & $-$0.011 & [$-$0.048, 0.022] & 0.47 & 0.01 & $-$0.062 & 0.051 & [0.025, 0.077] \\
Gemma 4 & 0.157 & 0.043$^{*}$ & [0.008, 0.078] & 0.72 & 0.03 & $-$0.036 & 0.079 & [0.047, 0.111] \\
GPT-5.4 & 0.095 & $-$0.019 & [$-$0.055, 0.016] & 0.43 & 0.02 & $-$0.067 & 0.047 & [0.023, 0.075] \\
GPT-5.4-mini & 0.152 & 0.038$^{*}$ & [0.000, 0.074] & 0.65 & 0.03 & $-$0.043 & 0.081 & [0.049, 0.113] \\
Llama 4 Scout & 0.132 & 0.017 & [$-$0.021, 0.057] & 0.49 & 0.02 & $-$0.061 & 0.078 & [0.046, 0.111] \\
Qwen3.5 & 0.169 & 0.055$^{**}$ & [0.017, 0.092] & 0.68 & 0.03 & $-$0.040 & 0.095 & [0.061, 0.128] \\
Mistral 24B & 0.069 & $-$0.045$^{**}$ & [$-$0.083, $-$0.011] & 0.28 & 0.01 & $-$0.082 & 0.037 & [0.018, 0.057] \\
Mistral 7B & 0.039 & $-$0.075$^{***}$ & [$-$0.110, $-$0.042] & 0.21 & 0.00 & $-$0.091 & 0.016 & [0.003, 0.030] \\
\midrule
\multicolumn{9}{l}{\textbf{B. Civility, mentions of Democrats (coefficient with the human labels $-$0.014; 594 texts)}} \\
\addlinespace[2pt]
\multicolumn{9}{l}{\textit{No pretrained decoder}} \\
RoBERTa, fine-tuned & $-$0.021 & $-$0.008 & [$-$0.073, 0.056] & 0.62 & 0.11 & 0.007 & $-$0.014 & [$-$0.067, 0.036] \\
Bridge, random decoder & $-$0.054 & $-$0.041 & [$-$0.108, 0.034] & 0.44 & 0.13 & 0.009 & $-$0.050 & [$-$0.092, $-$0.004] \\
\addlinespace[3pt]
\multicolumn{9}{l}{\textit{Pretrained decoder, trained on the labels}} \\
Mistral 7B, QLoRA & $-$0.024 & $-$0.011 & [$-$0.067, 0.049] & 0.59 & 0.09 & 0.007 & $-$0.018 & [$-$0.059, 0.025] \\
Bridge, Mistral 7B & $-$0.011 & 0.003 & [$-$0.056, 0.064] & 0.65 & 0.13 & 0.007 & $-$0.004 & [$-$0.049, 0.044] \\
Bridge, Gemma 3 & -- & -- & -- & -- & -- & -- & -- & -- \\
\addlinespace[3pt]
\multicolumn{9}{l}{\textit{Pretrained decoder, prompted}} \\
Gemma 3 & 0.080 & 0.093$^{*}$ & [0.015, 0.175] & 0.41 & 0.06 & 0.009 & 0.084 & [0.024, 0.145] \\
Gemma 4 & 0.012 & 0.026 & [$-$0.050, 0.105] & 0.11 & 0.00 & 0.012 & 0.014 & [$-$0.018, 0.048] \\
GPT-5.4 & 0.004 & 0.017 & [$-$0.061, 0.100] & 0.50 & 0.10 & 0.008 & 0.009 & [$-$0.055, 0.077] \\
GPT-5.4-mini & 0.030 & 0.043 & [$-$0.040, 0.122] & 0.53 & 0.11 & 0.008 & 0.035 & [$-$0.032, 0.103] \\
Llama 4 Scout & 0.054 & 0.068 & [$-$0.019, 0.152] & 0.50 & 0.13 & 0.008 & 0.059 & [$-$0.008, 0.130] \\
Qwen3.5 & 0.034 & 0.047 & [$-$0.033, 0.130] & 0.28 & 0.04 & 0.010 & 0.037 & [$-$0.015, 0.091] \\
Mistral 24B & 0.030 & 0.043 & [$-$0.036, 0.123] & 0.19 & 0.02 & 0.011 & 0.032 & [$-$0.011, 0.078] \\
Mistral 7B & 0.023 & 0.037 & [$-$0.041, 0.121] & 0.23 & 0.03 & 0.011 & 0.026 & [$-$0.022, 0.077] \\
\bottomrule
\end{tabular}

\medskip
\begin{minipage}{\textwidth}
\footnotesize \textit{Note:} \textit{Coefficient} is the coefficient on the group with the model's labels, and \textit{Bias} is its difference from the coefficient with the human labels. $r$ is recall and $f$ the false-positive rate, over all texts. \textit{Attenuation} and \textit{Differential} sum to the bias. Intervals are from 2,000 bootstrap draws. Stars on the bias are from a regression of the model's error on the same regressors: $^{*}p<0.05$, $^{**}p<0.01$, $^{***}p<0.001$. The Gemma 3 bridge was trained on the nostalgia and misinformation tasks only.
\end{minipage}
\end{table}

\subsection*{D.3 Cure claims in the labeled sample and in the held-out claims}

\begin{figure}[!ht]
\centering
\includegraphics[width=\textwidth]{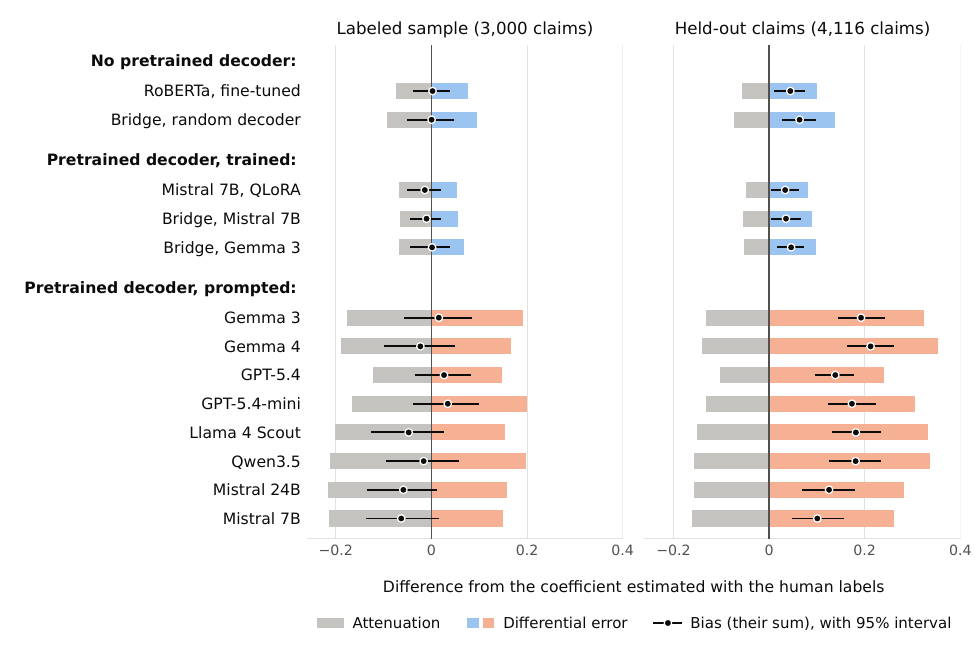}
\caption{Coefficient test for cure claims in the labeled sample and in the held-out claims.}
\label{fig:d-cure}
\begin{minipage}{\textwidth}
\footnotesize \textit{Note:} Points are the bias with 95\% bootstrap intervals. The two bars start at zero and sum to the bias: gray is attenuation and color is differential error.
\end{minipage}
\end{figure}

Figure~\ref{fig:d-cure} and Table~\ref{tab:d-labeled} show the same test for cure claims in the labeled sample. No model has a statistically significant bias there. For the prompted models this is the sum of two parts of opposite sign: attenuation lies between $-$0.22 and $-$0.12 and differential error between 0.15 and 0.20. For prompted Gemma 3, the bias of 0.015 is the sum of $-$0.177 and 0.192; in the held-out claims its bias of 0.192 is the sum of $-$0.132 and 0.325.

The two samples differ in their mix of classes, not in how the prompted models label a claim. The labeled sample contains one third of false claims by construction, and 60.4\% of its cure claims and 31.8\% of its other claims are false. The held-out claims keep the original mix, in which 84.8\% of the cure claims and 62.7\% of the other claims are false. Prompted Gemma 3 labels as false 75.0\% of the false cure claims and 45.5\% of the other false claims in the labeled sample, and 78.0\% and 42.0\% in the held-out claims. The same gap in recall produces more differential error when a larger share of the claims is false.

\begin{table}[!ht]
\centering
\caption{Coefficient test: cure claims in the labeled sample.}
\label{tab:d-labeled}
\scriptsize
\setlength{\tabcolsep}{3pt}
\begin{tabular}{lrrrrrrrr}
\toprule
 & Coefficient & Bias & 95\% interval & $r$ & $f$ & Attenuation & Differential & 95\% interval \\
\midrule
\multicolumn{9}{l}{\textbf{Misinformation, cure claims, labeled sample (coefficient with the human labels 0.292; 3,000 texts)}} \\
\addlinespace[2pt]
\multicolumn{9}{l}{\textit{No pretrained decoder}} \\
RoBERTa, fine-tuned & 0.294 & 0.002 & [$-$0.039, 0.039] & 0.81 & 0.07 & $-$0.075 & 0.077 & [0.043, 0.111] \\
Bridge, random decoder & 0.292 & 0.000 & [$-$0.051, 0.047] & 0.80 & 0.12 & $-$0.094 & 0.094 & [0.055, 0.133] \\
\addlinespace[3pt]
\multicolumn{9}{l}{\textit{Pretrained decoder, trained on the labels}} \\
Mistral 7B, QLoRA & 0.278 & $-$0.014 & [$-$0.051, 0.019] & 0.85 & 0.08 & $-$0.067 & 0.053 & [0.023, 0.084] \\
Bridge, Mistral 7B & 0.281 & $-$0.010 & [$-$0.044, 0.020] & 0.85 & 0.08 & $-$0.067 & 0.057 & [0.026, 0.087] \\
Bridge, Gemma 3 & 0.293 & 0.001 & [$-$0.044, 0.039] & 0.85 & 0.08 & $-$0.067 & 0.068 & [0.028, 0.104] \\
\addlinespace[3pt]
\multicolumn{9}{l}{\textit{Pretrained decoder, prompted}} \\
Gemma 3 & 0.307 & 0.015 & [$-$0.057, 0.085] & 0.48 & 0.09 & $-$0.177 & 0.192 & [0.128, 0.255] \\
Gemma 4 & 0.269 & $-$0.023 & [$-$0.098, 0.050] & 0.49 & 0.14 & $-$0.189 & 0.165 & [0.097, 0.231] \\
GPT-5.4 & 0.318 & 0.026 & [$-$0.034, 0.083] & 0.69 & 0.11 & $-$0.122 & 0.148 & [0.095, 0.203] \\
GPT-5.4-mini & 0.326 & 0.034 & [$-$0.038, 0.099] & 0.57 & 0.14 & $-$0.167 & 0.201 & [0.134, 0.264] \\
Llama 4 Scout & 0.244 & $-$0.048 & [$-$0.127, 0.027] & 0.47 & 0.16 & $-$0.201 & 0.154 & [0.087, 0.225] \\
Qwen3.5 & 0.275 & $-$0.016 & [$-$0.095, 0.057] & 0.35 & 0.08 & $-$0.213 & 0.197 & [0.129, 0.263] \\
Mistral 24B & 0.233 & $-$0.059 & [$-$0.135, 0.012] & 0.30 & 0.04 & $-$0.216 & 0.158 & [0.094, 0.226] \\
Mistral 7B & 0.229 & $-$0.063 & [$-$0.137, 0.017] & 0.32 & 0.05 & $-$0.213 & 0.150 & [0.085, 0.219] \\
\bottomrule
\end{tabular}

\medskip
\begin{minipage}{\textwidth}
\footnotesize \textit{Note:} \textit{Coefficient} is the coefficient on the group with the model's labels, and \textit{Bias} is its difference from the coefficient with the human labels. $r$ is recall and $f$ the false-positive rate, over all texts. \textit{Attenuation} and \textit{Differential} sum to the bias. Intervals are from 2,000 bootstrap draws. Stars on the bias are from a regression of the model's error on the same regressors: $^{*}p<0.05$, $^{**}p<0.01$, $^{***}p<0.001$.
\end{minipage}
\end{table}

\subsection*{D.4 Other groups in the misinformation task}

Table~\ref{tab:d-other} reports the test for the other two groups defined for the misinformation task before the analysis. The pattern differs from the one for cure claims. For claims about China, the prompted models bring the coefficient closer to zero by 0.08 to 0.14 in the labeled sample and by 0.04 to 0.11 in the held-out claims. For claims from tweets, they bring it closer to zero by 0.11 to 0.24 and by 0.06 to 0.23. For these two groups the bias of the prompted models is almost entirely attenuation: their differential error on claims about China in the labeled sample is at most 0.04 in absolute value.

\begin{table}[!ht]
\centering
\caption{Coefficient test for claims about China and claims from tweets.}
\label{tab:d-other}
\scriptsize
\setlength{\tabcolsep}{3pt}
\begin{tabular}{lrrrrrrrr}
\toprule
 & \multicolumn{4}{c}{Claims about China} & \multicolumn{4}{c}{Claims from tweets} \\ \cmidrule(lr){2-5} \cmidrule(l){6-9}
 & \multicolumn{2}{c}{Labeled ($-$0.172)} & \multicolumn{2}{c}{Held-out ($-$0.159)} & \multicolumn{2}{c}{Labeled (0.333)} & \multicolumn{2}{c}{Held-out (0.321)} \\
 & Bias & Differential & Bias & Differential & Bias & Differential & Bias & Differential \\
\midrule
\multicolumn{9}{l}{\textit{No pretrained decoder}} \\
RoBERTa, fine-tuned & $-$0.011 & $-$0.055 & $-$0.039$^{*}$ & $-$0.082 & $-$0.035$^{***}$ & 0.050 & 0.045$^{***}$ & 0.131 \\
Bridge, random decoder & $-$0.019 & $-$0.074 & $-$0.031 & $-$0.086 & $-$0.084$^{***}$ & 0.024 & $-$0.020 & 0.092 \\
\addlinespace[3pt]
\multicolumn{9}{l}{\textit{Pretrained decoder, trained on the labels}} \\
Mistral 7B, QLoRA & 0.000 & $-$0.040 & $-$0.068$^{***}$ & $-$0.104 & $-$0.042$^{***}$ & 0.034 & 0.015 & 0.088 \\
Bridge, Mistral 7B & $-$0.006 & $-$0.046 & 0.001 & $-$0.040 & $-$0.037$^{***}$ & 0.039 & 0.017 & 0.099 \\
Bridge, Gemma 3 & $-$0.008 & $-$0.047 & $-$0.045$^{**}$ & $-$0.084 & $-$0.043$^{***}$ & 0.034 & 0.019 & 0.098 \\
\addlinespace[3pt]
\multicolumn{9}{l}{\textit{Pretrained decoder, prompted}} \\
Gemma 3 & 0.106$^{***}$ & 0.001 & 0.084$^{***}$ & $-$0.015 & $-$0.183$^{***}$ & 0.018 & $-$0.185$^{***}$ & 0.015 \\
Gemma 4 & 0.111$^{***}$ & 0.000 & 0.042$^{*}$ & $-$0.063 & $-$0.237$^{***}$ & $-$0.022 & $-$0.199$^{***}$ & 0.014 \\
GPT-5.4 & 0.081$^{***}$ & 0.009 & 0.051$^{**}$ & $-$0.025 & $-$0.106$^{***}$ & 0.033 & $-$0.055$^{***}$ & 0.098 \\
GPT-5.4-mini & 0.142$^{***}$ & 0.043 & 0.113$^{***}$ & 0.013 & $-$0.143$^{***}$ & 0.047 & $-$0.182$^{***}$ & 0.019 \\
Llama 4 Scout & 0.141$^{***}$ & 0.022 & 0.109$^{***}$ & $-$0.003 & $-$0.143$^{***}$ & 0.086 & $-$0.192$^{***}$ & 0.036 \\
Qwen3.5 & 0.141$^{***}$ & 0.015 & 0.114$^{***}$ & $-$0.002 & $-$0.243$^{***}$ & 0.000 & $-$0.231$^{***}$ & 0.005 \\
Mistral 24B & 0.130$^{***}$ & 0.002 & 0.110$^{***}$ & $-$0.007 & $-$0.241$^{***}$ & 0.006 & $-$0.225$^{***}$ & 0.012 \\
Mistral 7B & 0.114$^{***}$ & $-$0.012 & 0.101$^{***}$ & $-$0.020 & $-$0.219$^{***}$ & 0.024 & $-$0.216$^{***}$ & 0.027 \\
\bottomrule
\end{tabular}

\medskip
\begin{minipage}{\textwidth}
\footnotesize \textit{Note:} The coefficient with the human labels is in parentheses. \textit{Bias} is the coefficient with the model's labels minus the coefficient with the human labels, and \textit{Differential} is the part of the bias due to differential error; the rest is attenuation. Stars on the bias: $^{*}p<0.05$, $^{**}p<0.01$, $^{***}p<0.001$.
\end{minipage}
\end{table}

\subsection*{D.5 Replication of the original nostalgia study on the manifesto corpus}

The labeled sample of the nostalgia task was drawn from a corpus of party manifestos for which there are no human labels. To see how the choice of model affects a published result, each model trained on the labels is trained once on all labeled sentences and, with prompted Mistral 7B and prompted Gemma 3, labels the 1,195,743 sentences of the corpus. The share of nostalgic sentences in each manifesto is standardized, and Model 6 of Table 1 in the original study is estimated for each measure: the share is regressed on the party's cultural conservatism, government status, lagged vote share and lagged unemployment, with random intercepts for country, party and election (1,379 manifestos).

Table~\ref{tab:d-mp} reports the coefficient on cultural conservatism. It is positive and statistically significant with every measure, so the choice of model does not overturn the original finding. Its size depends on the model. It is 0.124 with RoBERTa and 0.200 with prompted Gemma 3, a difference of 0.076 whose interval excludes zero. The two bridges are 0.04 above RoBERTa, with intervals that barely exclude zero, and the differences for QLoRA and for prompted Mistral 7B are not distinguishable from zero. There is no benchmark with human labels in this corpus. RoBERTa is the reference by choice, and the original study's own measure gives a smaller coefficient than any of the models.

\begin{table}[!ht]
\centering
\caption{Coefficient on cultural conservatism in the replication of the original nostalgia study, by measure of nostalgia.}
\label{tab:d-mp}
\footnotesize
\setlength{\tabcolsep}{4pt}
\begin{tabular}{lrrrr}
\toprule
 & Coefficient & (SE) & Difference from RoBERTa & 95\% interval \\
\midrule
Original study's measure & 0.049$^{*}$ & (0.023) & $-$0.075 & [$-$0.115, $-$0.048] \\
RoBERTa, fine-tuned & 0.124$^{***}$ & (0.023) & -- & -- \\
Mistral 7B, QLoRA & 0.141$^{***}$ & (0.023) & 0.017 & [$-$0.024, 0.058] \\
Bridge, Mistral 7B & 0.162$^{***}$ & (0.023) & 0.038 & [0.001, 0.081] \\
Bridge, Gemma 3 & 0.168$^{***}$ & (0.023) & 0.043 & [0.001, 0.087] \\
Mistral 7B, prompted & 0.167$^{***}$ & (0.024) & 0.043 & [$-$0.020, 0.096] \\
Gemma 3, prompted & 0.200$^{***}$ & (0.022) & 0.076 & [0.027, 0.120] \\
\bottomrule
\end{tabular}

\medskip
\begin{minipage}{\textwidth}
\footnotesize \textit{Note:} Linear mixed models with the standardized share of nostalgic sentences in a manifesto as the outcome. \textit{Difference from RoBERTa} is the difference between the two coefficients, with a 95\% interval from 1,000 bootstrap draws that resample parties. $^{*}p<0.05$, $^{**}p<0.01$, $^{***}p<0.001$.
\end{minipage}
\end{table}

\end{document}